\documentclass{article}

\usepackage{microtype}
\usepackage{graphicx}
\usepackage{subcaption}
\usepackage{booktabs}
\usepackage{placeins}
\usepackage{float}
\usepackage{hyperref}

\usepackage[preprint]{icml2027}
\makeatletter\renewcommand{\Notice@String}{\textit{Preprint.}}\makeatother
\usepackage{colortbl}

\usepackage{amsmath}
\usepackage{amssymb}
\usepackage{mathtools}
\usepackage{amsthm}
\usepackage[capitalize,noabbrev]{cleveref}
\usepackage{siunitx}
\newcommand{\secrow}[2]{\multicolumn{#1}{@{}l}{\textit{#2}}}
\newcommand{\best}{\bfseries}
\newcommand{\snd}[3]{{\phantom{#1}\underline{#2}\phantom{#3}}}

\newcommand{\yes}{{\checkmark}}
\newcommand{\no}{{$\times$}}
\newcommand{\hd}[2]{{\begin{tabular}[c]{@{}c@{}}#1\\#2\end{tabular}}}

\usepackage{tabularx}
\usepackage{multirow}
\newcommand{\headspan}[1]{{\multirow{2}{*}[-2.6pt]{#1}}}
\newcommand{\headspanb}[1]{{\multirow{2}{*}[-7.4pt]{#1}}}
\newlength{\eqcol}

\newcommand{\groupspan}[1]{{\multirow{4}{*}[-0.9pt]{#1}}}
\newcommand{\familyspan}[1]{{\multirow{8}{*}[-1.9pt]{\rotatebox{90}{#1}}}}
\newcolumntype{L}{>{\raggedright\arraybackslash}X}
\newcolumntype{H}{>{\raggedright\arraybackslash\hangindent=1em\hangafter=1}X}

\theoremstyle{plain}
\newtheorem{theorem}{Theorem}[section]
\newtheorem{proposition}[theorem]{Proposition}

\theoremstyle{remark}

\newcommand{\method}{FMC}
\newcommand{\methodplus}{\method\textsuperscript{+}}

\newcommand{\cfid}{C-FID}
\newcommand{\E}{\mathbb{E}}
\newcommand{\R}{\mathbb{R}}
\newcommand{\F}{\mathcal{F}}
\newcommand{\xhat}{\hat{x}_0}
\newcommand{\eps}{\epsilon}
\DeclareMathOperator{\clip}{clip}

\icmltitlerunning{More Steps Do Not Help: Overcoming Sampling Bias in Time-Series Diffusion Models}

\begin{document}

\twocolumn[
  \icmltitle{More Steps Do Not Help: \\ Overcoming Sampling Bias in Time-Series Diffusion Models}

  \begin{icmlauthorlist}
    \icmlauthor{Du Yin}{unsw}
    \icmlauthor{Estrid He}{rmit}
    \icmlauthor{Juli\'an Jer\'onimo Ba\~nuelos}{rmit,aalto}
    \icmlauthor{Yang Yang}{unsw}
    \icmlauthor{Feng Hu}{rmit}
    \icmlauthor{Yuchen Luo}{rmit}
    \icmlauthor{Yue Tan}{griffith}
    \icmlauthor{Hao Xue}{hkustgz,unsw}
    \icmlauthor{Stephan Sigg}{aalto}
    \icmlauthor{Flora Salim}{unsw}
  \end{icmlauthorlist}
  \icmlaffiliation{unsw}{University of New South Wales, Sydney, Australia}
  \icmlaffiliation{rmit}{RMIT University, Melbourne, Australia}
  \icmlaffiliation{aalto}{Aalto University, Espoo, Finland}
  \icmlaffiliation{griffith}{Griffith University, Brisbane, Australia}
  \icmlaffiliation{hkustgz}{Hong Kong University of Science and Technology (Guangzhou), Guangzhou, China}
  \icmlcorrespondingauthor{Du Yin}{du.yin@unsw.edu.au}

  \icmlkeywords{diffusion models, time series generation, fast sampling, exposure bias, calibration}

  \vskip 0.3in
]

\hypersetup{pdftitle={More Steps Do Not Help: Overcoming Sampling Bias in Time-Series Diffusion Models},pdfsubject={},pdfauthor={Du Yin, Estrid He, Juli\'an Jer\'onimo Ba\~nuelos, Yang Yang, Feng Hu, Yuchen Luo, Yue Tan, Hao Xue, Stephan Sigg, Flora Salim}}
\printAffiliationsAndNotice{}

\begin{abstract}
Fast solvers for time-series diffusion models aim to match samplers of hundreds of steps in about 20 network evaluations.
Across six model families and eleven data sets, we find that the best fast solver already does, yet in four families both it and the long samplers miss the mean and the power spectrum of real data.
The main cause is that the sampling states drift away from the noised training data, whose mean and spectrum are known exactly.
Forward-Marginal Calibration (\method{}) steers the states back to these values without retraining or extra network evaluations per sample, and \methodplus{} also corrects the final output.
With 20 evaluations, \method{} lowers Context-FID, a distance to real data, by 60\% to 74\% relative to full-length deterministic samplers in the four families.
On 110 newly trained models, \methodplus{} lowers it by 59\% relative to the uncalibrated solver.
\end{abstract}

\section{Introduction}
\label{sec:intro}

Synthetic time series are used to simulate brain recordings \citep{vetter2024generating}, to train activity classifiers on motion-sensor signals \citep{oppel2025similarity} and to augment scarce data for forecasting \citep{yin2026uplots}.
In such applications, a generated series must follow the right level and fluctuate with the right strength at each time scale.
The mean at each time step, or mean profile, captures this level, whereas the power spectrum describes the fluctuations by splitting their variance across frequencies.
Diffusion models are widely used for this task \citep{yang2024survey}, and recent work improves both their training and their sampling.
In training, Diffusion-TS adds a loss on Fourier coefficients \citep{yuan2024diffusionts}, and PaD-TS trains for statistics of the whole data set \citep{li2025padts}.
In sampling, solvers such as DDIM \citep{song2021ddim}, DPM-Solver++ \citep{lu2022dpmpp} and UniPC \citep{zhao2023unipc} aim to reproduce a full-length sampler of 250 to 1000 steps in about 20 network evaluations.
Few studies check whether the full-length sampler itself delivers the level and the spectrum of the data.

\begin{figure*}[t]
  \centering
  \includegraphics[width=\textwidth]{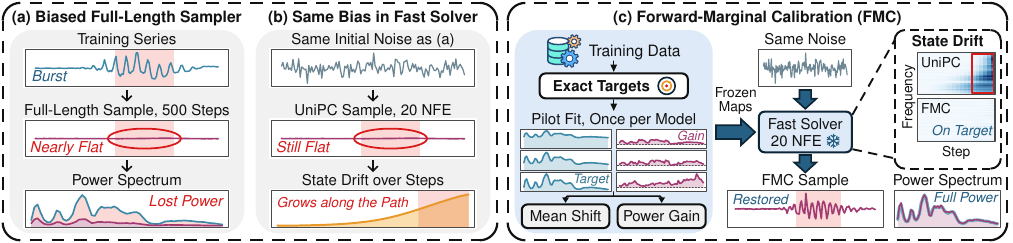}
  \caption{\method{} restores the power that full-length and fast samplers lose, shown for Diffusion-TS on Insect-256 (blue for data, magenta for samples). (a)~The full-length sampler keeps about a fifth of the training power. (b)~From the same noise, UniPC with 20 network evaluations (NFE) repeats this error because its states drift away from the noised data. (c)~\method{} fits mean shifts and power gains to exact targets once and keeps them frozen. Pink marks the burst, the lost power and the steps with the largest drift. The examples are selected, and about two thirds of the full-length samples are as flat as the one in (a).}
  \label{fig:one}
\end{figure*}

We therefore ask what the additional steps buy.
We measure quality by Context-FID, the time-series analogue of FID, which compares generated and real series in the feature space of a learned encoder (lower is better).
Across six model families and eleven data sets, UniPC with 20 evaluations and the full-length deterministic sampler agree within 10\% in more than 90\% of settings.
Hundreds of steps thus bring almost no improvement.
In four of the six families, however, the full-length sampler averages 6 to 27 times the Context-FID between training and test data, and the fast solver shares this gap.
We call this the sampling bias. Even a solver that reproduced the full-length sampler exactly would inherit it.

\begin{figure*}[t]
  \centering
  \includegraphics[width=\textwidth]{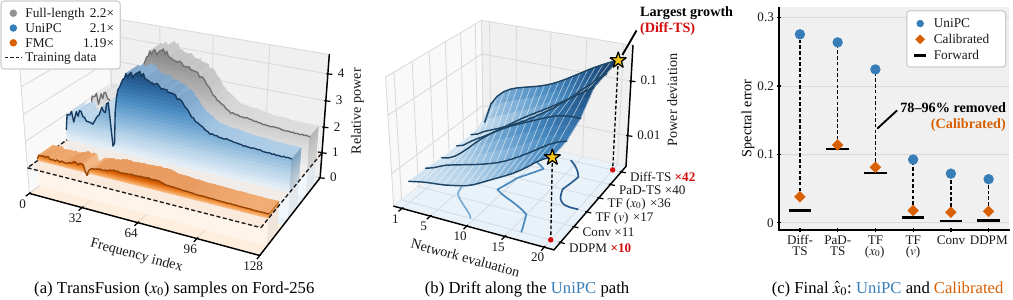}
  \caption{Where the bias comes from and what the calibration removes. (a)~Generated sample power relative to training data at each frequency for TransFusion ($x_0$) on Ford-256. The dashed plane is the training level, and the key gives total power. (b)~State-power deviation from the forward marginal along the UniPC path for six families (mean over eleven data sets). Factors give the growth from the first to the last evaluation, and stars mark the extremes. Floor lines are contours at 0.01, 0.03, and 0.1. (c)~Spectral error of the last clean prediction for inputs from noised training data (Forward), the UniPC path, and the \method{} path without the self-check (Calibrated). Percentages give the removed share of the gap between UniPC and Forward. In all figures, Diff-TS is Diffusion-TS, TF is TransFusion, Conv is a convolutional network and DDPM is a Transformer (\cref{sec:protocol}).}
  \label{fig:bias}
\end{figure*}

Part of the explanation is known from image generation.
A diffusion model is trained on noised data, but during sampling it receives states it has produced itself, and its errors accumulate.
Image methods reduce this exposure bias \citep{ning2023input} by rescaling the predicted noise \citep{ning2024elucidating} or shifting the time input \citep{li2024timeshift}.
One method for guided sampling moves the spectrum towards the power law of natural images \citep{kim2026spectral}.
Time series share no such law, because a sinusoid, a chaotic system and an insect's wing beat have different spectra.
Even the direction of the error changes, as \citet{kobayashi2026spectral} also find for image models.
Diffusion-TS generates 21\% of the training power on insect recordings, too little at every frequency (\cref{fig:one}a,b), whereas a TransFusion variant \citep{sikder2023transfusion} generates 219\% on engine recordings, too much at every frequency (\cref{fig:bias}a).
The first needs its fluctuations amplified and the second needs them damped, so the correction target must come from the data set itself.

The forward process supplies this target exactly.
It only scales the data and adds independent white noise, so the mean and the power spectrum of the noised data are known at every noise level.
When fed noised data at the last sampling step, the networks of two of the four affected families still predict nearly the right spectrum.
Forward-marginal calibration (\method{}) therefore steers the sampling states towards the noised data.
Along the path of a fast solver, it shifts the state to the known mean and rescales each frequency to the known power (\cref{fig:one}c, \cref{fig:method}).
We measure the solver's own mean and power once on a pilot batch and freeze the resulting maps, so calibration needs no retraining, no strength parameter and no additional network evaluation per sample.
In the other two families, the network also errs on noised data, so \methodplus{} extends \method{} with a final map on the output.
A self-check on validation data chooses the fast solver or \method{}, and in \methodplus{} also tests the final map.

With 20 evaluations, \method{} lowers Context-FID by 60\% to 74\% relative to the full-length deterministic samplers of the four affected families, which need at least 12 times as many evaluations (\cref{tab:main}).
Relative to the fast solver, \method{} lowers Context-FID by 54\% over all six families, against 31\% for the best of six corrections from image diffusion.
We chose the final map after seeing these results, so we test \methodplus{} on newly trained held-out models, where it lowers the solver's Context-FID by 59\%.

Our contributions are as follows.
\begin{itemize}
  \setlength{\itemsep}{1pt}
  \item We show that a solver with 20 evaluations already matches full-length sampling, and that both miss the mean and the spectrum of the data in four of six families. We trace this error to drifting sampling states and, in two families, also to the network.
  \item We introduce \method{} and its extension \methodplus{}, which calibrate a fast solver to the exact mean and power spectrum of the forward process. With the self-check, every family improves on this solver or stays within 1\% of it on every data set.
  \item On the published PaD-TS and TransFusion benchmarks, \method{} has a lower Context-FID than the public full-length samplers in all eight settings, four per paper.
\end{itemize}

Code: \url{https://github.com/lixus7/FMC}.

\section{Related Work}
\label{sec:related}

\paragraph{Time-series diffusion and samplers.}
Diffusion models for time series cover generation \citep{yuan2024diffusionts,li2025padts,sikder2023transfusion,naiman2024utilizing,crabbe2024frequency}, imputation \citep{tashiro2021csdi} and forecasting \citep{rasul2021timegrad,kollovieh2023tsdiff}.
Rectified flows sample in a few steps but require training a new model \citep{hu2024flowts}, whereas the ODE solvers developed for images \citep{song2021ddim,lu2022dpm,lu2022dpmpp,zhao2023unipc,karras2022edm} apply directly to existing time-series models.
These solvers approach the exact solution of the ODE defined by the model and inherit its error, which we measure and correct.
Our earlier sampler, StrideDiffusion \citep{yin2026stridediffusion}, chooses each step size from the activity of the frequency bands to use fewer network evaluations.
By contrast, \method{} keeps the step grid of a standard solver and corrects the bias that full-length sampling shares.

\paragraph{Exposure bias.}
\citet{ning2023input} identify the mismatch between training and sampling inputs in image models and reduce it by perturbing inputs during training.
Later methods keep the trained model fixed and rescale the predicted noise \citep{ning2024elucidating}, shift the time input \citep{li2024timeshift}, match the variance of a long run \citep{yao2025manifold}, reweight wavelet bands \citep{yu2025frequency} or correct the signal-to-noise ratio \citep{yu2026snrt}.
Closest to our work, \citet{kobayashi2026spectral} find that the direction of the spectral mismatch varies across image models and time steps.
They fit a power-law-based curve to the spectra of predictions on noised training images and guide each prediction towards it.
For guided sampling, \citet{kim2026spectral} derive the spectrum of noisy images from a power law and move samples towards it with a chosen strength.
Time series follow no common curve, and their mean changes along the sequence.
\method{} therefore fits closed-form maps to exact targets from the forward process, with no strength or step size to tune.
Forecasting models also shift and scale network inputs or features to normalise a series \citep{kim2022revin} or to separate its components \citep{deng2023ttsnorm,deng2024scnn}.

\paragraph{Spectral analysis of diffusion.}
For Gaussian data, the sampling dynamics decouple across the eigendirections of the covariance, which helps to analyse solver error \citep{pierret2025gaussian} and to design noise schedules \citep{benita2025spectral}.
\citet{lin2024common} trace the limited brightness range of generated images to the terminal signal-to-noise ratio and correct it with a new schedule and fine-tuning.
We use the linear-Gaussian case to explain how a denoiser can be accurate on noised data and still produce the wrong spectrum, however finely the ODE is solved.

\section{More Steps Do Not Remove the Error}
\label{sec:bias}

\subsection{Preliminaries and Metrics}
\label{sec:background}
\label{sec:stats}

A time series $x_0 \in \R^{L \times d}$ has length $L$ and $d$ channels.
The forward process turns it into $x_t = \alpha_t x_0 + \sigma_t \eps$ with $\eps \sim \mathcal{N}(0, I)$ and $\alpha_t^2 + \sigma_t^2 = 1$, for noise levels $t = 0, \dots, T-1$ \citep{ho2020ddpm}.
We call the distribution of $x_t$ the \emph{forward marginal} at level $t$.
Trained on these marginals, the network predicts $x_0$, $\eps$ or $v = \alpha_t \eps - \sigma_t x_0$ \citep{salimans2022progressive}, and each choice yields a clean prediction $\xhat(x_t, t)$.

Full-length samplers visit all $T$ levels, either with fresh noise along the way \citep{ho2020ddpm} or deterministically as DDIM with $T$ steps \citep{song2021ddim}.
Fast solvers integrate the probability-flow ODE \citep{song2021sde} on a grid of $N \ll T$ levels.
We test DDIM, DPM-Solver++(2M) \citep{lu2022dpmpp} and UniPC \citep{zhao2023unipc}, taking UniPC with $N = 20$ network function evaluations (NFE) as our base solver.

To evaluate samples, let $m \in \R^{L \times d}$ be the mean at each time step and channel, and let $\F$ be the unnormalised discrete Fourier transform along time.
The power of the fluctuation around the mean at frequency $k$ and channel $c$ is
\begin{equation}
  P_{k,c} = \tfrac{1}{L}\, \E\, \big| \F(x - m)_{k,c} \big|^2 .
  \label{eq:power}
\end{equation}
We write $\mu$ and $P$ for the mean and the power of the training data.
The \emph{mean-profile shift} is the root mean square of $m - \mu$ in units of the standard deviation of the training data.
The \emph{spectral error} averages $|\log (P^{\mathrm{gen}}_{k,c} / P_{k,c})|$ over frequencies and channels.
We compute the third measure, Context-FID (\cfid{}) \citep{jeha2022psagan}, as the Fr\'echet distance \citep{heusel2017fid} between generated and real sequences in the feature space of a TS2Vec encoder \citep{yue2022ts2vec}.
Lower is better.
Replacing the generated sequences by subsets of the training data gives the real-data level.

\begin{figure*}[t]
  \centering
  \includegraphics[width=\textwidth]{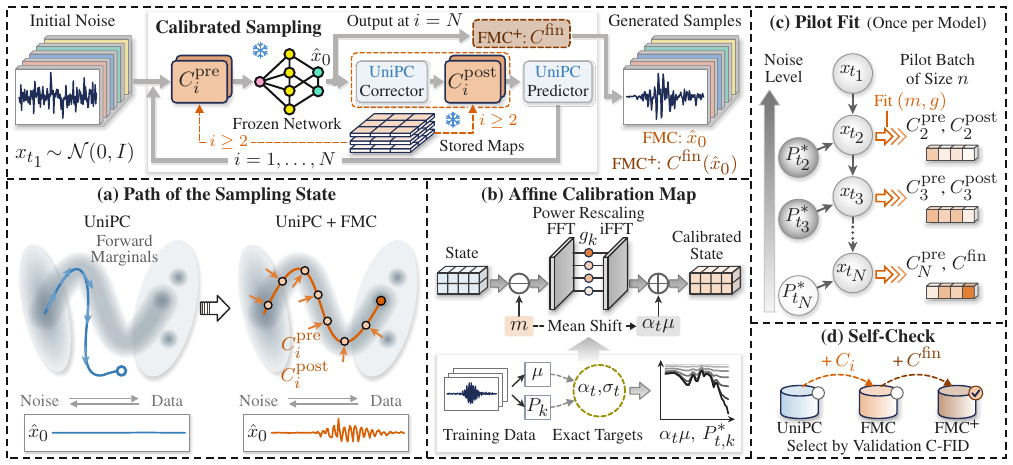}
  \caption{Overview of \method{}. Top: from the second evaluation on, stored maps act on the state before the frozen network and after the corrector. \method{} returns the last clean prediction, and \methodplus{} first applies the final map $C^{\mathrm{fin}}$ to it. (a)~Sampling paths. Distance from the forward marginals is the measured deviation of state power (Diffusion-TS, Insect-256), and the cards show final samples from one noise draw. (b)~The map shifts the mean and rescales the power at each frequency to targets computed from training data. (c)~Maps are fitted once per model on a pilot batch. (d)~A self-check on validation data selects UniPC, \method{}, or \methodplus{}.}
  \label{fig:method}
\end{figure*}

\subsection{Few and Many Steps Give the Same Error}
\label{sec:same}

The fast solver and the full-length sampler reach nearly the same \cfid{} (\cref{fig:biasfull}a).
A setting is one model family on one data set, with results averaged over its trained models, and the number in a data set name is the sequence length (\cref{sec:protocol}).
In more than 90\% of settings, the \cfid{} of 20-NFE UniPC is within 10\% of that of the full-length deterministic sampler.
Yet the full-length sampler averages 6 to 27 times the real-data level for Diffusion-TS, PaD-TS and the TransFusion variants with $x_0$- and $v$-prediction, which we call the high-bias families (\cref{tab:main}).
The convolutional network and the DDPM Transformer stay closer, at 1.6 and 2.2 times that level, and form the low-bias families.
The mean-profile shift and the spectral error show the same pattern (\cref{fig:biasfull}).
The power can be too high or too low, so no fixed correction fits all settings.
About a third of the high-bias settings exceed the training power by more than 5\% at the majority of frequencies, and another third fall more than 5\% short (\cref{fig:spectra}).

\subsection{Where the Error Arises}
\label{sec:path}

If more steps do not help, the error comes from the network or its inputs.
To separate them, we give the network a forward-noised training sequence or the state reached by UniPC.
We compare the spectral error of the last clean prediction over four frequency bands (\cref{fig:bias}c, \cref{app:data}).

For the convolutional network, the DDPM Transformer, Diffusion-TS and TransFusion ($v$), the prediction from forward inputs has nearly the right spectrum, with an error of at most 0.018.
On sampler states, this error is at least 0.064, so it arises along the path.
In all six families, the power of the states departs from that of the forward marginal.
This state-power deviation, the mean absolute log ratio of the two powers over the bands, grows by a factor of 10 to 42 along the path and ends lowest in the two low-bias families (\cref{fig:bias}b).
PaD-TS and TransFusion ($x_0$) drift in the same way, but their networks also err on forward inputs, with errors of 0.108 and 0.073.
We correct this second error at the output (\cref{sec:final}).

\begin{table*}[t]
  \caption{\cfid{} across six families (geometric mean over eleven data sets, lower is better). Best in bold, second best underlined per row within each model set. Reductions compare \method{} (\methodplus{} on held-out models) with UniPC at the same NFE. \cref{tab:mainall} lists all samplers.}
  \label{tab:main}
  \centering
  \definecolor{cF5A868}{HTML}{F5A868}\definecolor{cA8A8A8}{HTML}{A8A8A8}\definecolor{cB34A00}{HTML}{B34A00}%
\setlength{\unitlength}{1pt}%
\fontsize{8.5}{10.2}\selectfont\setlength{\tabcolsep}{3.591pt}\renewcommand{\arraystretch}{0}\setlength{\extrarowheight}{0pt}%
\setlength{\aboverulesep}{0pt}\setlength{\belowrulesep}{0pt}\setlength{\cmidrulekern}{2.5pt}%
\begin{tabular}{@{}l@{\hspace{6pt}}l@{\hspace{5pt}}r@{\hspace{6pt}}c cc@{\hspace{8pt}}l cc@{\hspace{8pt}}l@{\hspace{14pt}}cc@{\hspace{8pt}}l@{}}
\noalign{\vskip 0.800pt}
\rule[-2.79pt]{0pt}{12.20pt}\raisebox{-11.60pt}[0pt][0pt]{Bias} & \raisebox{-11.60pt}[0pt][0pt]{Family} & \raisebox{-11.60pt}[0pt][0pt]{$T$} & \multicolumn{7}{c@{\hspace{14pt}}}{Benchmark models (real data = 1)} & \multicolumn{3}{c@{}}{Held-out models (UniPC = 1)} \\
\noalign{\vskip-13.000pt}
\specialrule{0.8pt}{0pt}{0pt}
\noalign{\vskip 12.200pt}
\noalign{\vskip 0.400pt}
\rule[-2.79pt]{0pt}{11.20pt} &  &  & Full length & \multicolumn{3}{c}{20 NFE} & \multicolumn{3}{c@{\hspace{14pt}}}{8 NFE} & \multicolumn{3}{c@{}}{20 NFE} \\
\noalign{\vskip-11.600pt}
\arrayrulecolor{black}\cmidrule[0.4pt](lr{\dimexpr16.5pt-\tabcolsep\relax}){4-10}\cmidrule[0.4pt](l){11-13}\arrayrulecolor{black}
\noalign{\vskip 11.200pt}
\noalign{\vskip 0.400pt}
\rule[-3.79pt]{0pt}{12.20pt} &  &  & DDIM & UniPC & +\,FMC & {\color{cB34A00}Reduction} & UniPC & +\,FMC & {\color{cB34A00}Reduction} & +\,FMC & +\,FMC\textsuperscript{+} & {\color{cB34A00}Reduction} \\
\noalign{\vskip-12.600pt}
\arrayrulecolor{black}\cmidrule[0.4pt](lr){4-4}\cmidrule[0.4pt](lr){5-7}\cmidrule[0.4pt](lr{\dimexpr16.5pt-\tabcolsep\relax}){8-10}\cmidrule[0.4pt](l){11-13}\arrayrulecolor{black}
\noalign{\vskip 12.200pt}
\noalign{\vskip 0.500pt}
\rule[-2.79pt]{0pt}{12.20pt}\raisebox{-16.80pt}[0pt][0pt]{High} & Diffusion-TS & 500 & \makebox[19.12pt][r]{5.71} & \makebox[19.12pt][r]{5.48} & \makebox[14.88pt][r]{\textbf{2.28}} & \begin{picture}(35.0,0)\put(0,-0.49){\color{cF5A868}\rule{13.99pt}{6.6pt}}\put(0,-2.79){\color{cA8A8A8}\rule{0.35pt}{12.20pt}}\put(16.59,0){58\%}\end{picture} & \makebox[19.12pt][r]{5.10} & \makebox[14.88pt][r]{\underline{2.44}} & \begin{picture}(35.0,0)\put(0,-0.49){\color{cF5A868}\rule{12.53pt}{6.6pt}}\put(0,-2.79){\color{cA8A8A8}\rule{0.35pt}{12.20pt}}\put(15.13,0){52\%}\end{picture} & \makebox[14.88pt][r]{\underline{0.41}} & \makebox[14.88pt][r]{\textbf{0.40}} & \begin{picture}(35.0,0)\put(0,-0.49){\color{cF5A868}\rule{14.46pt}{6.6pt}}\put(0,-2.79){\color{cA8A8A8}\rule{0.35pt}{12.20pt}}\put(17.06,0){60\%}\end{picture} \\
\noalign{\vskip-12.700pt}
\specialrule{0.5pt}{0pt}{0pt}
\noalign{\vskip 12.200pt}
\rule[-2.79pt]{0pt}{11.20pt} & TransFusion ($v$) & 1000 & \makebox[19.12pt][r]{6.97} & \makebox[19.12pt][r]{7.02} & \makebox[14.88pt][r]{\textbf{2.03}} & \begin{picture}(35.0,0)\put(0,-0.49){\color{cF5A868}\rule{17.07pt}{6.6pt}}\put(0,-2.79){\color{cA8A8A8}\rule{0.35pt}{11.20pt}}\put(19.67,0){71\%}\end{picture} & \makebox[19.12pt][r]{9.30} & \makebox[14.88pt][r]{\underline{2.26}} & \begin{picture}(35.0,0)\put(0,-0.49){\color{cF5A868}\rule{18.16pt}{6.6pt}}\put(0,-2.79){\color{cA8A8A8}\rule{0.35pt}{11.20pt}}\put(20.76,0){76\%}\end{picture} & \makebox[14.88pt][r]{\underline{0.27}} & \makebox[14.88pt][r]{\textbf{0.26}} & \begin{picture}(35.0,0)\put(0,-0.49){\color{cF5A868}\rule{17.86pt}{6.6pt}}\put(0,-2.79){\color{cA8A8A8}\rule{0.35pt}{11.20pt}}\put(20.46,0){74\%}\end{picture} \\
\rule[-2.79pt]{0pt}{11.20pt} & PaD-TS & 250--500 & \makebox[19.12pt][r]{17.95} & \makebox[19.12pt][r]{17.38} & \makebox[14.88pt][r]{\textbf{6.04}} & \begin{picture}(35.0,0)\put(0,-0.49){\color{cF5A868}\rule{15.66pt}{6.6pt}}\put(0,-2.79){\color{cA8A8A8}\rule{0.35pt}{11.20pt}}\put(18.26,0){65\%}\end{picture} & \makebox[19.12pt][r]{19.31} & \makebox[14.88pt][r]{\underline{6.96}} & \begin{picture}(35.0,0)\put(0,-0.49){\color{cF5A868}\rule{15.35pt}{6.6pt}}\put(0,-2.79){\color{cA8A8A8}\rule{0.35pt}{11.20pt}}\put(17.95,0){64\%}\end{picture} & \makebox[14.88pt][r]{\underline{0.38}} & \makebox[14.88pt][r]{\textbf{0.28}} & \begin{picture}(35.0,0)\put(0,-0.49){\color{cF5A868}\rule{17.40pt}{6.6pt}}\put(0,-2.79){\color{cA8A8A8}\rule{0.35pt}{11.20pt}}\put(20.00,0){72\%}\end{picture} \\
\rule[-3.79pt]{0pt}{12.20pt} & TransFusion ($x_0$) & 1000 & \makebox[19.12pt][r]{27.39} & \makebox[19.12pt][r]{26.07} & \makebox[14.88pt][r]{\underline{7.03}} & \begin{picture}(35.0,0)\put(0,-0.49){\color{cF5A868}\rule{17.53pt}{6.6pt}}\put(0,-3.79){\color{cA8A8A8}\rule{0.35pt}{12.20pt}}\put(20.13,0){73\%}\end{picture} & \makebox[19.12pt][r]{21.19} & \makebox[14.88pt][r]{\textbf{6.65}} & \begin{picture}(35.0,0)\put(0,-0.49){\color{cF5A868}\rule{16.46pt}{6.6pt}}\put(0,-3.79){\color{cA8A8A8}\rule{0.35pt}{12.20pt}}\put(19.06,0){69\%}\end{picture} & \makebox[14.88pt][r]{\underline{0.29}} & \makebox[14.88pt][r]{\textbf{0.19}} & \begin{picture}(35.0,0)\put(0,-0.49){\color{cF5A868}\rule{19.50pt}{6.6pt}}\put(0,-3.79){\color{cA8A8A8}\rule{0.35pt}{12.20pt}}\put(22.10,0){81\%}\end{picture} \\
\noalign{\vskip 0.350pt}
\rule[-2.79pt]{0pt}{12.20pt}\raisebox{-5.60pt}[0pt][0pt]{Low} & Conv & 1000 & \makebox[19.12pt][r]{\underline{1.61}} & \makebox[19.12pt][r]{\textbf{1.60}} & \makebox[14.88pt][r]{\textbf{1.60}} & \begin{picture}(35.0,0)\put(0,-2.79){\color{cA8A8A8}\rule{0.35pt}{12.20pt}}\put(2.62,0){0\%}\end{picture} & \makebox[19.12pt][r]{2.89} & \makebox[14.88pt][r]{2.01} & \begin{picture}(35.0,0)\put(0,-0.49){\color{cF5A868}\rule{7.27pt}{6.6pt}}\put(0,-2.79){\color{cA8A8A8}\rule{0.35pt}{12.20pt}}\put(9.87,0){30\%}\end{picture} & \makebox[14.88pt][r]{1.00} & \makebox[14.88pt][r]{1.00} & \begin{picture}(35.0,0)\put(0,-2.79){\color{cA8A8A8}\rule{0.35pt}{12.20pt}}\put(2.62,0){0\%}\end{picture} \\
\noalign{\vskip-12.550pt}
\arrayrulecolor{black!45}\cmidrule[0.35pt]{1-13}\arrayrulecolor{black}
\noalign{\vskip 12.200pt}
\rule[-3.79pt]{0pt}{12.20pt} & DDPM & 1000 & \makebox[19.12pt][r]{2.22} & \makebox[19.12pt][r]{2.25} & \makebox[14.88pt][r]{\textbf{2.00}} & \begin{picture}(35.0,0)\put(0,-0.49){\color{cF5A868}\rule{2.60pt}{6.6pt}}\put(0,-3.79){\color{cA8A8A8}\rule{0.35pt}{12.20pt}}\put(5.20,0){11\%}\end{picture} & \makebox[19.12pt][r]{2.93} & \makebox[14.88pt][r]{\underline{2.14}} & \begin{picture}(35.0,0)\put(0,-0.49){\color{cF5A868}\rule{6.48pt}{6.6pt}}\put(0,-3.79){\color{cA8A8A8}\rule{0.35pt}{12.20pt}}\put(9.08,0){27\%}\end{picture} & \makebox[14.88pt][r]{\textbf{0.94}} & \makebox[14.88pt][r]{\textbf{0.94}} & \begin{picture}(35.0,0)\put(0,-0.49){\color{cF5A868}\rule{1.44pt}{6.6pt}}\put(0,-3.79){\color{cA8A8A8}\rule{0.35pt}{12.20pt}}\put(4.04,0){6\%}\end{picture} \\
\noalign{\vskip 0.500pt}
\multicolumn{3}{@{}l}{All families} & \rule[-3.79pt]{0pt}{13.20pt}\makebox[19.12pt][r]{6.42} & \makebox[19.12pt][r]{6.31} & \makebox[14.88pt][r]{\textbf{2.93}} & \begin{picture}(35.0,0)\put(0,-0.49){\color{cF5A868}\rule{12.85pt}{6.6pt}}\put(0,-3.79){\color{cA8A8A8}\rule{0.35pt}{13.20pt}}\put(15.45,0){54\%}\end{picture} & \makebox[19.12pt][r]{7.40} & \makebox[14.88pt][r]{\underline{3.21}} & \begin{picture}(35.0,0)\put(0,-0.49){\color{cF5A868}\rule{13.58pt}{6.6pt}}\put(0,-3.79){\color{cA8A8A8}\rule{0.35pt}{13.20pt}}\put(16.18,0){57\%}\end{picture} & \makebox[14.88pt][r]{\underline{0.47}} & \makebox[14.88pt][r]{\textbf{0.41}} & \begin{picture}(35.0,0)\put(0,-0.49){\color{cF5A868}\rule{14.10pt}{6.6pt}}\put(0,-3.79){\color{cA8A8A8}\rule{0.35pt}{13.20pt}}\put(16.70,0){59\%}\end{picture} \\
\noalign{\vskip-13.700pt}
\specialrule{0.5pt}{0pt}{0pt}
\noalign{\vskip 13.200pt}
\specialrule{0.8pt}{0pt}{0pt}
\end{tabular}%
\end{table*}

\subsection{A Linear-Gaussian Explanation}
\label{sec:model}

A simple model shows how a network can be accurate on forward inputs at the last step yet produce the wrong spectrum.
The data are Gaussian with power $P_k$, and the denoiser is optimal for different powers $\tilde P_k$, which stand for the spectrum that the network has learned.

\begin{proposition}[proof in \cref{app:proofs}]
\label{prop:model}
Let the Fourier coefficients of the data be independent centred Gaussians with power $P_k > 0$.
Let the denoiser be the posterior mean for powers $\tilde P_k > 0$, that is $D_t(x)_k = \alpha_t \tilde P_k\, x_k / (\alpha_t^2 \tilde P_k + \sigma_t^2)$.
Let $x_t$ follow the probability-flow ODE of this denoiser from the pure-noise endpoint $x_T \sim \mathcal{N}(0, I)$ with $\alpha_T = 0$.
Then for every $k$:
\textup{(i)}~At every level $t$, the state has power $\alpha_t^2 \tilde P_k + \sigma_t^2$, so its ratio to the forward marginal $\rho_t(k) = (\alpha_t^2 \tilde P_k + \sigma_t^2) / (\alpha_t^2 P_k + \sigma_t^2)$ moves monotonically from one at $t = T$ to $\tilde P_k / P_k$ at zero noise.
\textup{(ii)}~As the noise vanishes, the power of the clean prediction tends to $\tilde P_k$ along this path and to $P_k$ for forward inputs.
\end{proposition}

By part~(i), the state starts with the right power and moves steadily away from the forward marginal until the sample has the power $\tilde P_k$ learned by the denoiser in place of $P_k$.
This drift occurs in the exact solution of the ODE, so a finer grid only approaches the same wrong spectrum.
The sample loses power where $\tilde P_k < P_k$ and gains power where $\tilde P_k > P_k$, which explains why the direction of the error varies.
By part~(ii), the prediction from forward inputs still ends at the correct power $P_k$, because an almost clean input already has the right spectrum.
The learned spectrum thus reaches the sample only through the drifting states.
Keeping the states on the forward marginals therefore restores the spectrum of the final prediction.

\section{Forward-Marginal Calibration}
\label{sec:method}

The analysis suggests steering the states of a fast solver towards the forward marginals.
Their mean and power spectrum, in which the samples err, are known exactly.

\subsection{Exact Targets from the Forward Process}
\label{sec:targets}

The forward process is linear, and its noise is white and independent of the data.
The state at level $t$ therefore has mean $\alpha_t \mu$, and by \cref{eq:power} its fluctuation has power
\begin{equation}
  P^{\ast}_{t,k,c} = \alpha_t^2 P_{k,c} + \sigma_t^2 .
  \label{eq:target}
\end{equation}
Both targets hold for any data distribution.
We consider unconditional generation and compute both once from the whole training set (\cref{fig:method}b).

\subsection{Affine Calibration Map}
\label{sec:map}

For a batch of states at level $t$ with mean $m$ and power $Q_{k,c}$, the calibration map moves the mean to $\alpha_t \mu$ and amplifies or damps each frequency until its power meets the target (\cref{fig:method}b).
We set the gains
\begin{equation}
  g_{k,c} = \clip\!\Big( \sqrt{P^{\ast}_{t,k,c} / Q_{k,c}},\; \tfrac{1}{2},\; 2 \Big)
  \label{eq:gain}
\end{equation}
and define the map
\begin{equation}
  C(x) = \alpha_t \mu + \F^{-1}\big( g \odot \F(x - m) \big).
  \label{eq:map}
\end{equation}
The clip guards against extreme gains. When it is inactive, the states of the batch meet the target exactly.
Among all gains that reach the target power, those in \cref{eq:gain} change the state the least, and for Gaussian states and targets with covariances diagonal over frequencies and channels, the map is the optimal transport map (Proposition~\ref{prop:least} in \cref{app:proofs}).

\begin{figure*}[t]
  \centering
  \includegraphics[width=\textwidth]{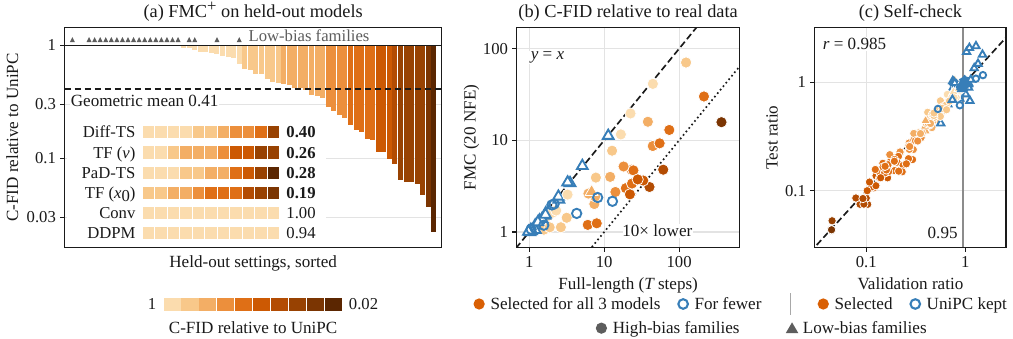}
  \caption{Calibration lowers \cfid{} most where bias is large, and the self-check selects models that benefit. Fill colour gives \cfid{} relative to UniPC, and triangles mark the two low-bias families. (a)~\methodplus{} in all 66 held-out settings. The strips show each family's eleven settings with their geometric mean (values in \cref{tab:tencells}). (b)~20-NFE \method{} against the full-length deterministic sampler on the benchmark, both relative to the real-data level (66 settings). Filled points show the 39 settings with \method{} selected for all three models. (c)~\method{}-to-UniPC \cfid{} ratio on validation versus test data for the 198 benchmark models ($r$ on the log scale, dashed line $y=x$). Filled points show the 133 selected models. The vertical line marks the 0.95 cutoff of \cref{sec:protocol}.}
  \label{fig:results}
\end{figure*}

\begin{figure*}[t]
  \centering
  \includegraphics[width=\textwidth]{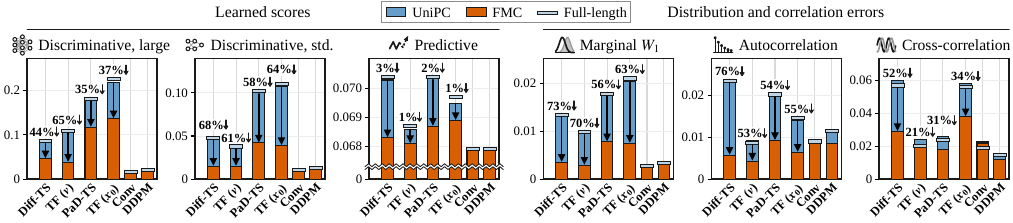}
  \caption{Further measures on the benchmark (mean over each family's data sets, lower is better). Percentages give the reduction from UniPC to \method{}, computed from the rounded means. The Predictive axis is broken. The large discriminative score uses a larger classifier than the standard one (std.). Cross-correlation uses data sets with more than one channel.}
  \label{fig:metrics}
\end{figure*}

\subsection{Frozen Maps from a Pilot Batch}
\label{sec:pilot}

Estimating $m$ and $Q$ from the batch being generated would couple the samples and tie the result to the batch size.
\method{} therefore estimates them once, on a pilot batch of $n$ noise sequences that runs through the calibrated solver.
From step $i = 2$ on, after the pure-noise start, it fits, applies and stores a map $C^{\mathrm{pre}}_i$ before each network evaluation and $C^{\mathrm{post}}_i$ after UniPC corrects the state (\cref{fig:method}c).
Sampling then applies them at the same points (\cref{fig:method}, \cref{alg:fmc} in \cref{app:sampler}), so each sample depends only on its own noise.

\subsection{Final Map in \methodplus{}}
\label{sec:final}

The sampler returns the network's last prediction, which can miss the data power even when the states meet their targets.
This happens for PaD-TS and TransFusion ($x_0$), whose networks err on forward inputs.
\methodplus{} therefore applies a final map $C^{\mathrm{fin}}$ of the form in \cref{eq:map} to this prediction, with the training mean $\mu$ and power $P_{k,c}$ as targets (\cref{fig:method}).
We fit it on the pilot batch and freeze it.

\subsection{Self-Check and Cost}
\label{sec:check}

A model that is already accurate needs no calibration, so a self-check on validation data decides whether to calibrate each model (\cref{fig:method}d).
We sample a fresh batch of $n$ noise sequences with and without calibration and compute the \cfid{} of both outputs against the validation data.
We keep the calibration when it lowers this \cfid{} by more than a fixed margin and the gain holds in nearly all bootstrap replicates \citep{efron1979bootstrap}.
Otherwise, \method{} returns the base solver.
\methodplus{} applies this test with and without the final map and keeps the passing variant with the lower \cfid{}.

\label{sec:cost}
Once per model, the pilot fit needs $nN$ network evaluations and the self-check $2nN$.
Each sample then costs $N$ network evaluations and at most two affine maps per step.

\section{Experiments}
\label{sec:experiments}

\subsection{Experimental Setup}
\label{sec:protocol}

\paragraph{Data and models.}
We use eleven data sets with sequence lengths from 23 to 256, split by sequence into training, validation and test parts (\cref{app:data}, \cref{tab:datasets}).
Seven are synthetic, including Van der Pol and Lorenz trajectories and sparse spikes.
The other four are real data: Tiselac \citep{ienco2017tiselac}, InsectSound \citep{chen2014flying}, and Crop and Ford from the UCR archive \citep{dau2019ucr}.
Four of the six model families use public code: Diffusion-TS \citep{yuan2024diffusionts}, PaD-TS \citep{li2025padts}, and TransFusion \citep{sikder2023transfusion} with $x_0$- and $v$-prediction.
The other two are a DDPM Transformer \citep{ho2020ddpm} and a DiffWave-style convolutional network \citep{kong2021diffwave} (\cref{app:models}).
Our benchmark has 198 models, three per setting, and we sample each model with three random seeds.

\begin{figure*}[t]
\begin{minipage}[t]{\columnwidth}
  \vspace{0pt}
  \centering
  \includegraphics[width=\linewidth]{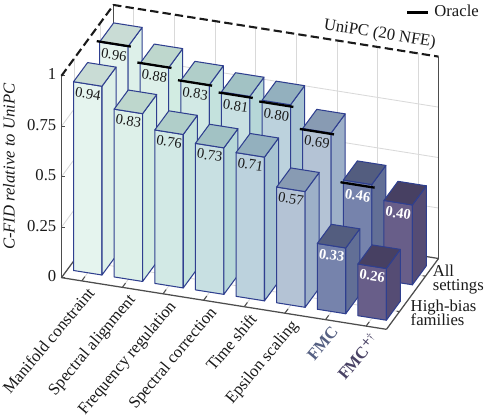}
  \caption{Comparison with training-free corrections on the benchmark. Bars show geometric-mean \cfid{} (lower is better) relative to 20-NFE UniPC (dashed edge at 1, values in \cref{tab:baselines}). The back row covers all 66 settings, and the front row covers the 44 high-bias settings. Short black lines mark the oracle, which picks the best parameters for each setting on test \cfid{}. $^{\dagger}$The final map of \methodplus{} was chosen on these models, and \cref{tab:main} evaluates \methodplus{} on held-out models.}
  \label{fig:baselines}
\end{minipage}\hfill
\begin{minipage}[t]{\columnwidth}
  \vspace{0pt}
  \centering
  \includegraphics[width=\linewidth]{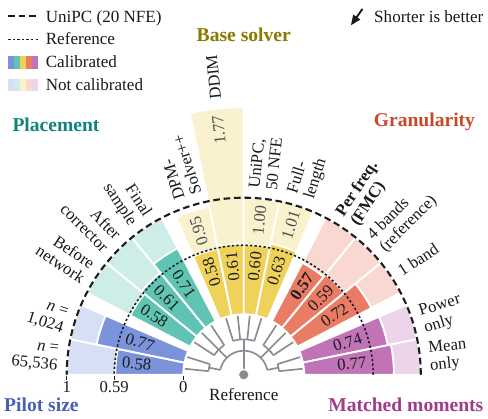}
  \caption{Ablations on 42 development models in 14 settings. All cells start at the inner ring, and their length is geometric-mean \cfid{} (lower is better) relative to 20-NFE UniPC (dashed arc). Pale cells and grey numbers show the same solver without calibration (UniPC in all groups except Base solver). DPM-Solver++ and DDIM use 20 NFE, and Full-length uses all $T$ steps. Each variant changes one element of the reference (4 bands, dotted arc, \cref{app:ablation}), and all calibrate without the self-check.}
  \label{fig:ablation}
\end{minipage}
\end{figure*}

\paragraph{Samplers and metrics.}
We compare both full-length samplers, three 20-NFE solvers on one grid (DDIM, DPM-Solver++, UniPC), and \method{} on UniPC with 20, 12 and 8 NFE.
Full-length results refer to the deterministic sampler, which has the lower average \cfid{} (\cref{tab:mainall}).
\looseness=-1 %
The pilot and self-check batches have $n = 16{,}384$ sequences each.
For every model, the self-check requires a \cfid{} that is below 0.95 times the uncalibrated value and lower in at least 95\% of 200 bootstrap replicates.
We fit the \cfid{} encoder on validation data and use test data as the reference.
\cref{fig:metrics} adds two discriminative scores, a predictive score \citep{yoon2019timegan,ang2023tsgbench} and three further statistics (\cref{app:data}).

\paragraph{Evaluation protocol.}
We evaluate each method on models that played no part in its design.
We developed \method{} on 141 separate models and evaluate it on the benchmark.
We chose the final map there, so we evaluate \methodplus{} on 110 held-out models (one or three per setting) trained afterwards from unused seeds on the same data sets.
\looseness=-1 %
In both evaluations, our methods achieve better results than the base solver, and \cref{app:prespec} describes the protocol.

\subsection{Comparison with Full-Length Samplers}
\label{sec:main}

With 20 evaluations, a calibrated solver outperforms samplers that take hundreds of steps.
In the four high-bias families, \method{} lowers \cfid{} by 60\% to 74\% relative to the full-length deterministic sampler, with 12 to 50 times fewer network evaluations (\cref{tab:main}).
After the one-time fit, sampling time falls almost in proportion, because the maps add at most 4.3\% to the time of UniPC (\cref{fig:timing}).
On Insect-256, where Diffusion-TS loses four fifths of the power, calibration restores it (\cref{fig:one}c).
\method{} matches or improves the \cfid{} of UniPC in every setting. In the two low-bias families, the self-check mostly keeps UniPC, which is already much closer to real data.
\method{} also beats the full-length deterministic sampler in every setting where the self-check selects it for all three models (\cref{fig:results}b).

\label{sec:calls}
Even with 8 NFE, \method{} on average halves the \cfid{} of the full-length sampler, whereas UniPC exceeds it by 15\% (\cref{fig:budget}a).
At 20 NFE, \method{} also lowers all six measures of \cref{fig:metrics} relative to UniPC in the four high-bias families.

\begin{figure*}[t]
  \centering
  \includegraphics[width=\textwidth]{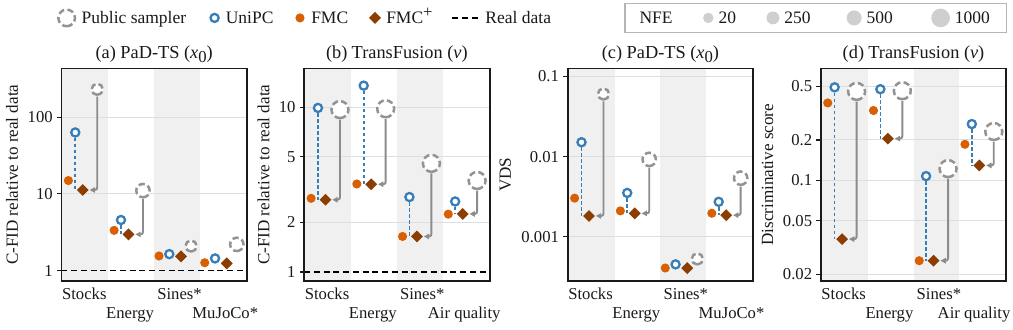}
  \caption{Results on the PaD-TS and TransFusion benchmarks (24 models). (a,~b)~\cfid{} relative to the real-data level (dashed line). (c,~d)~Original paper metrics: value distribution shift (VDS) for PaD-TS and the long-sequence discriminative score for TransFusion (lower is better). Arrows lead from the public sampler (250 to 1000 NFE, shown by circle size) and dashed lines from UniPC to \methodplus{}. All other samplers use 20 NFE. Asterisks mark data sets with independent test sequences. VDS compares samples with training sequences on all PaD-TS data sets, as in the public code. \cref{tab:home} lists all values.}
  \label{fig:home}
\end{figure*}

\subsection{Results on Held-Out Models}
\label{sec:ten}

On held-out models, \methodplus{} lowers the average \cfid{} of UniPC by 59\% and also beats \method{} and the final map alone (\cref{tab:main,tab:mainall}, \cref{fig:results}a).
Every setting improves on UniPC or stays within 1\% (\cref{tab:tencells}).

The final map helps where the network itself errs.
On PaD-TS and TransFusion ($x_0$), \methodplus{} lowers \cfid{} by a further 32\% relative to \method{}.
In the other four families, whose networks are accurate on forward inputs, the final map changes \cfid{} little (\cref{fig:tends}).
\methodplus{} also more than halves the mean-profile shift, high-frequency power error, autocorrelation error and marginal distance of UniPC.

\method{} samples also follow the Lorenz and Van der Pol equations about as closely as UniPC samples.
On Lorenz, the equation residual is on average 5\% lower, and in no setting of either system is it more than 5\% higher.
\method{} follows the Lorenz equations more closely than \methodplus{}, so we recommend \method{} for data that follow known equations.
Across 30 settings with a known structure, \methodplus{} raises the structural error of \method{} by more than 5\% in ten of them, and by at most a factor of 5.6 (\cref{app:ten}).

\subsection{Comparison with Training-Free Corrections}
\label{sec:baselines}

\method{} lowers \cfid{} by 54\% relative to UniPC, compared with 31\% for the strongest of six corrections developed for image models (\cref{fig:baselines}).
We test epsilon scaling \citep{ning2024elucidating}, time shift \citep{li2024timeshift}, the manifold constraint \citep{yao2025manifold}, frequency regulation \citep{yu2025frequency}, spectral correction guidance \citep{kim2026spectral} and spectral alignment \citep{kobayashi2026spectral}, and choose the parameters of each method per model with our self-check (\cref{app:baselines}).
\looseness=1 %
Epsilon scaling is the strongest and reaches only 32\% even with parameters chosen on test~data~(\mbox{\cref{tab:baselines}}).

Here, spectral correction guidance already uses our exact target from \cref{eq:target} in place of its power-law fit, yet it lowers \cfid{} by 19\%.
Beyond the target, \method{} also corrects the mean, treats frequencies and channels separately, and applies the same map to all samples.

\subsection{Analysis and Ablations}
\label{sec:checkres}

\paragraph{Self-check reliability.}
Gains on validation data predict gains on test data.
The validation and test \cfid{} ratios of calibrated to uncalibrated samples correlate at 0.985 on the log scale (\cref{fig:results}c).
All but one of the selected models improve on test data, and the self-check correctly skips nine of the ten models that calibration would degrade by more than 5\%.

\paragraph{What the calibration removes.}
\label{sec:removes}
Across the 66 settings, calibration without the self-check helps most where the states drift farthest, as expected if drift causes the error (\cref{app:full}).
On average across the data sets of each family, calibration removes 78\% to 96\% of the error that the path adds to the last prediction (\cref{fig:bias}c).
The fitted gains $g_{k,c}$ differ from one by less than 1\% on average, so small corrections at every step suffice.

\paragraph{Ablations.}
\label{sec:ablation}
On 42 development models of Diffusion-TS and the DDPM Transformer, we change one choice at a time in a reference version of \method{} with four frequency bands.
Matching both mean and power lowers \cfid{} more than matching either alone, and calibrating during sampling lowers it more than calibrating only the output (\cref{fig:ablation,fig:where}, \cref{tab:ablationfull}).
One gain per frequency lowers \cfid{} by 43\% relative to UniPC, compared with 28\% for one gain per channel, which shows that the drift differs between frequencies.
\looseness=1 %
The pilot batch needs to be large enough.
With our 16,384 sequences, the four-band reference lowers \cfid{} by 41\%, compared with 23\% for a pilot of 1,024, and a pilot four times larger than ours barely lowers it further.
The gain extends beyond UniPC, as calibration also lowers the \cfid{} of 20-NFE DDIM by about two thirds and that of the full-length sampler by more~than~a~third.

\subsection{Evaluation on Published Benchmarks}
\label{sec:six}

We also evaluate on the data sets and metrics of the PaD-TS and TransFusion papers, with 24 models trained with the public code (\cref{fig:home}, \cref{app:home}).
The public sampler runs each paper's code with all $T$ steps, and 20-NFE \method{} has a lower \cfid{} in all eight settings, on average by 66\%.
\methodplus{} lowers the \cfid{} of UniPC by 51\% (\cref{app:two}) and improves each paper's main metric over UniPC in every setting (\cref{fig:home}c,d).
In five of these settings, the test windows repeat or overlap the training windows and share the statistics that calibration targets.
The other three have independent sequences, and there \methodplus{} and \method{} lower the \cfid{} of UniPC by 23\% and 22\%.
On Sines and MuJoCo, the two Diffusion-TS data sets with independent sequences, \method{} also beats the full-length deterministic sampler (\cref{app:six}).

\section{Conclusion}
\label{sec:conclusion}

Across six families of time-series diffusion models, a 20-evaluation solver already matches hundreds of steps, so we correct the error that both share.
In four families, the samples miss the data mean and spectrum because the states drift from the forward marginals and, in two of these families, the network also errs.
The forward process gives the correct mean and spectrum at every noise level, and \method{} uses them to steer a 20-NFE solver.
This calibration lowers Context-FID by 60\% to 74\% relative to the full-length deterministic sampler in the four families, and \methodplus{} lowers it by 59\% relative to UniPC on held-out models.
The same targets exist wherever the forward process scales the data and adds independent white noise.

\section*{AI Disclosure Statement}

Large language model assistants were used substantially in this work.
They were used to search and summarise related literature, to write and debug the experiment and analysis code, and to launch and monitor the experiments.
They were also used to analyse the results and to draft and edit the text of this paper, including the proofs in \cref{app:proofs}.
The research question, the decisions at each stage and the evaluation criteria were set by the authors.
The acceptance criteria of each evaluation were fixed in writing before it was run.
The authors reviewed the code, results, proofs and text, and take full responsibility for the paper.

\section*{Impact Statement}

This paper presents work whose goal is to advance the field of Machine Learning.
There are many potential societal consequences of our work, none which we feel must be specifically highlighted here.

\renewcommand{\bibfont}{\small}\setlength{\bibsep}{7pt plus 1pt}
\bibliography{references}
\bibliographystyle{icml2027}

\newpage
\appendix
\onecolumn
\raggedbottom
\setlength{\parskip}{3pt plus 1pt}\setlength{\intextsep}{8pt plus 2pt}\setlength{\textfloatsep}{12pt plus 2pt}\setlength{\floatsep}{8pt plus 2pt}
\renewcommand{\topfraction}{0.95}\renewcommand{\bottomfraction}{0.9}\renewcommand{\textfraction}{0.05}\renewcommand{\floatpagefraction}{0.75}
\setcounter{topnumber}{4}\setcounter{bottomnumber}{3}\setcounter{totalnumber}{6}

\section{Proofs}
\label{app:proofs}

\subsection{Proof of Proposition~\ref{prop:model}}

The coefficients are independent, so we treat one frequency and drop the index $k$.
Let $\tilde p_t = \mathcal{N}(0, \alpha_t^2 \tilde P + \sigma_t^2)$ be the marginal at level $t$ of the forward process started from data with power $\tilde P$.
The denoiser $D_t$ is the posterior mean of the clean coefficient under this process.
By Tweedie's formula, the score of $\tilde p_t$ is $\nabla \log \tilde p_t(x) = (\alpha_t D_t(x) - x) / \sigma_t^2$.
The probability-flow ODE driven by this score transports $\tilde p_T$ to $\tilde p_t$ for every $t$ \citep{song2021sde}.
Since $\alpha_T = 0$ and $\sigma_T = 1$, the law of $x_T$ is $\tilde p_T$.
Hence $x_t \sim \tilde p_t$, and the state has power $\alpha_t^2 \tilde P + \sigma_t^2$.

Dividing by the power $\alpha_t^2 P + \sigma_t^2$ of the forward marginal gives $\rho_t$.
With $\lambda = \alpha_t^2 / \sigma_t^2$, we have $\rho = (\lambda \tilde P + 1) / (\lambda P + 1)$.
Its derivative in $\lambda$ is $(\tilde P - P) / (\lambda P + 1)^2$, which has a constant sign.
As the noise decreases, $\lambda$ increases from zero to infinity, so $\rho$ moves monotonically from one to $\tilde P / P$.
This proves (i).

The denoiser multiplies its input by $a = \alpha_t \tilde P / (\alpha_t^2 \tilde P + \sigma_t^2)$.
On the path, the input has power $\alpha_t^2 \tilde P + \sigma_t^2$, so the clean prediction has power
\[
  a^2 (\alpha_t^2 \tilde P + \sigma_t^2) = \frac{\alpha_t^2 \tilde P^2}{\alpha_t^2 \tilde P + \sigma_t^2} = \frac{\tilde P}{1 + s_t P / \tilde P},
  \qquad s_t = \frac{\sigma_t^2}{\alpha_t^2 P}.
\]
With an input from the forward marginal, which has power $\alpha_t^2 P + \sigma_t^2$, the clean prediction has power
\[
  a^2 (\alpha_t^2 P + \sigma_t^2) = \frac{\alpha_t^2 \tilde P^2 (\alpha_t^2 P + \sigma_t^2)}{(\alpha_t^2 \tilde P + \sigma_t^2)^2} = \frac{P\,(1 + s_t)}{(1 + s_t P / \tilde P)^2}.
\]
As $s_t$ tends to zero with the noise, the two powers tend to $\tilde P$ and $P$, which proves (ii). \qed

\subsection{Least-Change Property of the Calibration Map}

\begin{proposition}
\label{prop:least}
Let $z$ be a Fourier coefficient with $\E|z|^2 = Q > 0$ and let $P^{\ast} > 0$.
Among all $c \in \mathbb{C}$ with $\E|cz|^2 = P^{\ast}$, the gain $c = \sqrt{P^{\ast}/Q}$ minimises $\E|cz - z|^2$.
If the state and the target are Gaussian with covariances diagonal over frequencies and channels, and with no gain clipped, $C$ is the optimal transport map between them for the quadratic cost.
\end{proposition}

\emph{Proof.} For $c \in \mathbb{C}$, we have $\E|cz|^2 = |c|^2 Q$, so the constraint fixes $|c| = \sqrt{P^{\ast}/Q}$.
The cost is $\E|cz - z|^2 = |c - 1|^2 Q$.
On the circle of radius $\sqrt{P^{\ast}/Q}$, the point closest to one is the positive real number $c = \sqrt{P^{\ast}/Q}$.

For the second claim, let the state be $\mathcal{N}(m, A)$ and the target be $\mathcal{N}(\alpha_t \mu, B)$.
Both $A$ and $B$ are diagonal over frequencies and channels, with entries $Q_{k,c}$ and $P^{\ast}_{t,k,c}$.
For Gaussians with commuting covariances, the optimal transport map for the quadratic cost is $x \mapsto \alpha_t \mu + B^{1/2} A^{-1/2} (x - m)$ \citep{dowson1982frechet,knott1984optimal}.
In the Fourier basis, this is \cref{eq:map} with the gains of \cref{eq:gain} when no gain is clipped.
The gains are real and equal for a frequency and its conjugate, so $C$ maps real sequences to real sequences. \qed

\section{Pre-Specified Protocol and Outcomes}
\label{app:prespec}

Each evaluation reported here followed a written protocol that fixed the data sets, seeds, training recipes, samplers, self-check, metrics, criteria and evaluation code.
We recorded hashes of these files before the first run of each evaluation.
\cref{tab:criteria} lists the outcomes on the benchmark, the PaD-TS and TransFusion settings and the held-out models.

The benchmark covers 198 models in two stages, all separate from the 141 development models.
Stage~1 covers Diffusion-TS, the DDPM Transformer and the convolutional network.
Stage~2 applies \method{} unchanged to PaD-TS and the two TransFusion variants.
The 110 held-out models of \cref{app:ten} were trained to evaluate \methodplus{}.

An earlier version calibrated every model with four frequency bands and had no self-check.
It met two of its six pre-specified criteria on 99 models.
We then introduced one gain per frequency and the self-check, and these 99 models became development models.

All criteria in \cref{tab:criteria} except D2 are met.
D2 requires the self-check to apply \method{} to all three models in at least two of the three published settings with independent sequences.
It did so in one setting and calibrated one and two of the three models in the other two.
\method{} still lowers \cfid{} relative to UniPC in all three settings, by 42\%, 12\% and 5\%.

For the two prediction targets of TransFusion, \method{} lowers \cfid{} relative to UniPC by 73\% ($x_0$) and 71\% ($v$).
The self-check applies it in 11 and 8 settings.
By the rule of the protocol, this difference does not settle whether the gain depends on the prediction target.

\paragraph{Restarted jobs.}
We restarted five jobs that hit a memory or time limit, using identical code and seeds. They were one stage~2 self-check (PaD-TS on Tiselac-23), one job that sampled with the final map alone (Sines-96) and three PaD-TS training jobs of the held-out evaluation. On the published benchmarks, we also restarted one data preparation job after an error and two sampling jobs that were cancelled by mistake.
All stage~2 criteria still hold when this self-check counts as not applied, which leaves 8 applied PaD-TS settings.

\begin{table}[!t]
  \caption{Criteria fixed in advance and their outcomes. Counts $k/n$ give the settings that meet the condition, unless stated otherwise. Applied refers to the settings where the self-check keeps the calibration for all three models. Average ratios are geometric means of \cfid{} relative to the 20-NFE solver. Where a row holds two criteria, the values follow their order. ``No worse'' allows a margin of 0.01 for the discriminative score and 5\% for the predictive score.}
  \label{tab:criteria}\label{tab:criteria8}\label{tab:criteria10}
  \centering
  \footnotesize\renewcommand{\arraystretch}{0.93}
  \begin{tabularx}{\linewidth}{@{}l H l l c@{}}
\toprule
 & Criterion & Required & Observed & Met \\
\midrule
\secrow{5}{\method{} on the benchmark (A: stage 1, B: stage 2, 99 models and 33 settings each)} \\
\addlinespace[1pt]
A1, B1 & No harm: \cfid{} at most 1.05 times the 20-NFE solver & $\geq$\,30/33, $\geq$\,30/33 & 33/33, 33/33 & \yes \\
A2, B2 & Applied: below the 20-NFE solver in 8 of 9 runs & $\geq$\,9/11, $\geq$\,23/28 & 11/11, 28/28 & \yes \\
A3, B3 & Applied: at most 1.05 times the deterministic full-length sampler & $\geq$\,10/11, $\geq$\,26/28 & 11/11, 28/28 & \yes \\
A4, B4 & Applied: below the deterministic full-length sampler in 8 of 9 runs & $\geq$\,9/11, $\geq$\,21/28 & 10/11, 28/28 & \yes \\
A5, B5 & Applied: mean \cfid{} below the ancestral full-length sampler & $\geq$\,7/11, $\geq$\,17/28 & 10/11, 27/28 & \yes \\
A8, B6 & Discriminative score no worse than the deterministic full-length sampler & $\geq$\,29/33, $\geq$\,29/33 & 33/33, 32/33 & \yes \\
A9, B7 & Predictive score no worse than the deterministic full-length sampler & $\geq$\,29/33, $\geq$\,29/33 & 33/33, 32/33 & \yes \\
A6 & Applied: below each of the six corrections & $\geq$\,9/11 each & 9/11 to 11/11 & \yes \\
A7 & Applied: below the best of the six corrections per setting & $\geq$\,7/11 & 9/11 & \yes \\
A10 & Average ratio below that of each of the six corrections & all six & 0.72 vs.\ 0.82 to 0.96 & \yes \\
B8--B10 & PaD-TS ($x_0$), TransFusion ($x_0$), TransFusion ($v$): applied and below the 20-NFE solver in 8 of 9 runs & $\geq$\,6/11 each & 9/11, 11/11, 8/11 & \yes \\
\midrule
\secrow{5}{Corrections and the final map alone on the benchmark (sampling only)} \\
\addlinespace[1pt]
C1 & Applied in stage 2: below each of the six corrections & $\geq$\,21/28 each & 25/28 to 28/28 & \yes \\
C2 & Applied in stage 2: below all six corrections at once & $\geq$\,17/28 & 23/28 & \yes \\
C3 & Stage 2: average ratio below each correction selected by the check & all six & 0.30 vs.\ 0.58 to 0.95 & \yes \\
C4 & Stage 2: the same, with one hindsight configuration for all settings & all six & 0.30 vs.\ 0.98 to 1.94 & \yes \\
C5 & All 66 settings: average ratio below that of the final map alone & below & 0.46 vs.\ 0.55 & \yes \\
C6 & Applied: below the final map alone & $\geq$\,24/39 & 28/39 & \yes \\
\midrule
\secrow{5}{Published benchmarks: 24 models of PaD-TS and TransFusion (eight settings)} \\
\addlinespace[1pt]
D1 & No harm: \cfid{} at most 1.05 times the 20-NFE solver & $\geq$\,8/8 & 8/8 & \yes \\
D2 & Independent sequences: applied, with \method{} below the 20-NFE solver & $\geq$\,2/3 & 1/3 & \no \\
D3 & Independent sequences: \cfid{} at most that of the public sampler & $\geq$\,2/3 & 3/3 & \yes \\
\midrule
\secrow{5}{\methodplus{} on the same 24 models (sampling only)} \\
\addlinespace[1pt]
E1 & No harm: \cfid{} at most 1.05 times the 20-NFE solver & $\geq$\,8/8 & 8/8 & \yes \\
E2 & \cfid{} at most 1.05 times that of \method{} & $\geq$\,8/8 & 8/8 & \yes \\
E3 & Gain over \method{}: average ratio to \method{} below one & $<$\,1 & 0.94 & \yes \\
E4 & Gain over \method{}: lower in most settings where the choice changes & $\geq$\,4/7 & 6/7 & \yes \\
E5 & At most the \cfid{} of the final map alone & $\geq$\,6/8 & 8/8 & \yes \\
E6 & Average ratio below that of the final map alone & below & 0.49 vs.\ 0.61 & \yes \\
\midrule
\secrow{5}{\methodplus{} on the held-out models (110 models, all 66 settings)} \\
\addlinespace[1pt]
F1 & No harm: settings above 1.05 times the 20-NFE solver & $\leq$\,3/66 & 0/66 & \yes \\
F2 & \quad the same, among the 22 settings of PaD-TS and TransFusion ($x_0$) & 0 & 0 & \yes \\
F3 & \quad settings above 1.20 times the 20-NFE solver & 0 & 0 & \yes \\
F4 & Not worse than \method{}: settings above 1.05 times \method{} & $\leq$\,3/66 & 0/66 & \yes \\
F5 & \quad the same, among those 22 settings & 0 & 0 & \yes \\
F6 & Gain over \method{}: geometric mean of \methodplus{}/\method{} & $\leq$\,0.95 & 0.871 & \yes \\
F7 & \quad settings where \methodplus{} and \method{} choose differently & $\geq$\,10/66 & 39/66 & \yes \\
F8 & \quad of these, settings where \methodplus{} is lower & over half & 32/39 & \yes \\
F9 & Final map alone: settings with \methodplus{} at or below it & $\geq$\,50/66 & 62/66 & \yes \\
F10 & \quad average ratio below that of the final map alone & below & 0.412 vs.\ 0.573 & \yes \\
\bottomrule
\end{tabularx}

\end{table}

\section{Data Sets, Models and Training}
\label{app:data}

\cref{tab:datasets} lists the eleven data sets, which we split at random by sequence.
We scale every channel to $[0, 1]$, with fixed maps for the synthetic sets.
For the real sets, the 0.1st and 99.9th percentiles of the training part map to 0 and 1, and values outside this range are clipped.

The archive data of Crop-46 contain repeated sequences, so 24\% of its test sequences also occur in the training part.
This share is below 1\% on the other ten data sets.
Without Crop-46, \method{} lowers \cfid{} by 57\% to 73\% relative to the full-length deterministic sampler in the four high-bias families, and \methodplus{} lowers it by 55\% relative to UniPC on held-out models.

The validation and test parts have 2{,}048 and 4{,}096 sequences, except on Ford-256, with 1{,}024 and 2{,}048.
Insect-256 takes time steps 172 to 427 of InsectSound, and Ford-256 takes the first 256 steps of FordA and FordB.

The synthetic sets have a known structure that we check on generated samples.
For the Lorenz sets we compute the residual of the Lorenz equations by finite differences, and for the Van der Pol sets the residual between the velocity channels and the time derivative of the position channels.
Spikes-48 has one sparse channel, and we compare the fraction of exact zeros in generated samples with that of the training data, 0.787.

\paragraph{Further statistics.}
Four more statistics compare generated samples with the test data, and lower is better for each.
The four bands of \cref{sec:path} are the zero frequency and three bands split at one sixth and five twelfths of the Nyquist frequency.
The high-frequency power error is the absolute difference in total power in the highest band, and the autocorrelation error is the mean absolute difference over the first five lags.
The marginal distance is the Wasserstein-1 distance between the distributions of single values, averaged over channels, and the cross-correlation error sums the absolute differences between the channel correlation matrices, up to a constant factor.

\subsection{Models and Training}
\label{app:models}

\paragraph{Diffusion-TS.}
We use the public model with $x_0$-prediction, its combined $L_1$ and Fourier loss, and a cosine schedule with $T = 500$.
One rule sets the model size for every data set, and training takes 12{,}000 to 20{,}000 updates of the public loop, depending on the sequence length.
On Insect-256, calibration removes most of the bias, whereas longer training does not.
With the 500-step sampler, three development models have an average \cfid{} of 365 times the real-data level after standard training, and a model trained four times as long has 353 times that level. Calibrating that model lowers the \cfid{} to 16 times this level.

\paragraph{DDPM Transformer.}
A pre-norm Transformer encoder with width 128 and 4 layers predicts the noise under a linear schedule with $T = 1000$.
We train it for 20{,}000 or 30{,}000 updates using AdamW at a learning rate of $3 \times 10^{-4}$ with warm-up and cosine decay. We use batch size 256, gradient clipping at 1 and exponential weight averaging with decay 0.999.
On Lorenz-192, VdP-192 and Insect-256, we train four times as long under a rule fixed in advance from a development study of training length.

\paragraph{Convolutional network.}
A stack of dilated one-dimensional convolutions with gated activations and skip connections, as in DiffWave, predicts $v$ under a cosine schedule with $T = 1000$.
We train it with the loop of the DDPM Transformer.

\paragraph{PaD-TS.}
We use the public code with its network, $x_0$-prediction, cosine schedule and loss.
Data sets with fewer than ten channels use the public configuration with hidden size 128, $T = 250$ and 70{,}000 updates. Tiselac-23 uses the public configuration with hidden size 256, $T = 500$ and 100{,}000 updates.
The three one-channel data sets use the squared error alone, an option of the public code, because the population-level loss term needs more than one channel.
Our models reach the level of three models trained with the unchanged public script.
On Stocks and Energy at length 24, they score 0.064 and 0.0086 in value distribution shift (VDS), compared with 0.066 and 0.0080 for the script. In functional dependency distribution shift (FDDS), they score 0.279 and 0.093, compared with 0.244 and 0.080 (lower is better for both).

\paragraph{TransFusion.}
We use the public code with its default Transformer encoder of hidden size 256, 8 heads and 6 layers, a cosine schedule with $T = 1000$, and 80{,}000 updates of the public loop.
$v$-prediction is the default of the code and $x_0$-prediction one of its options, and the two variants are otherwise identical.

\subsection{Settings for Published Benchmarks}

\cref{tab:homedata} lists the eight settings, each with three models.
PaD-TS uses the public configuration of each data set, and TransFusion uses the defaults of the public training script, with $v$-prediction and 5{,}000 epochs.
The loading and generation functions of the two repositories produce all data except MuJoCo, where our simulation provides 7{,}000 training sequences and the public code simulates 10{,}000 at run time.

\begin{table}[!t]
  \centering
  \begin{minipage}[t]{0.33\linewidth}
    \centering
    \caption{Benchmark data sets. The number in each name is the sequence length. Train is the number of training sequences.}
    \label{tab:datasets}
    \footnotesize\setlength{\tabcolsep}{5pt}
    \begin{tabular}{@{}l S[table-format=2.0] S[table-format=5.0]@{}}
\toprule
Data set & {Channels} & {Train} \\
\midrule
GP-24 & 4 & 10000 \\
Sines-96 & 5 & 10000 \\
VdP-48 & 4 & 10000 \\
VdP-192 & 4 & 10000 \\
Lorenz-64 & 3 & 10000 \\
Lorenz-192 & 3 & 10000 \\
Spikes-48 & 3 & 10000 \\
\midrule
Tiselac-23 & 10 & 30000 \\
Crop-46 & 1 & 17000 \\
Insect-256 & 1 & 30000 \\
Ford-256 & 1 & 6295 \\
\bottomrule
\end{tabular}

  \end{minipage}\hfill
  \begin{minipage}[t]{0.63\linewidth}
    \centering
    \caption{The eight settings from the PaD-TS and TransFusion papers. Asterisks mark data sets of independent sequences. The others are overlapping windows of one long series.}
    \label{tab:homedata}
    \footnotesize\setlength{\tabcolsep}{4pt}
    \begin{tabular}{@{}l S[table-format=2.0] S[table-format=5.0] S[table-format=4.0] S[table-format=4.0] S[table-format=3.0] S[table-format=4.0] S[table-format=6.0]@{}}
\toprule
 & & \multicolumn{3}{c}{Sequences} & \multicolumn{3}{c}{Training} \\
\cmidrule(lr){3-5}\cmidrule(l){6-8}
Data set & {Channels} & {Train} & {Val.} & {Test} & {Hidden} & {$T$} & {Updates} \\
\midrule
\secrow{8}{PaD-TS, length 24} \\
Sines\rlap{$^{\ast}$} & 5 & 10000 & 2048 & 4096 & 128 & 250 & 70000 \\
MuJoCo\rlap{$^{\ast}$} & 14 & 7000 & 1500 & 1500 & 256 & 500 & 100000 \\
Stocks & 6 & 3662 & 1831 & 1831 & 128 & 250 & 70000 \\
Energy & 28 & 19712 & 9856 & 9856 & 256 & 500 & 100000 \\
\midrule
\secrow{8}{TransFusion, length 100} \\
Sines\rlap{$^{\ast}$} & 5 & 4000 & 2048 & 4096 & 256 & 1000 & 80000 \\
Stocks & 6 & 2868 & 1434 & 718 & 256 & 1000 & 60000 \\
Energy & 28 & 15708 & 2048 & 3928 & 256 & 1000 & 310000 \\
Air quality & 13 & 7406 & 2048 & 1852 & 256 & 1000 & 145000 \\
\bottomrule
\end{tabular}

  \end{minipage}
\end{table}

\section{Sampler, Calibration and Self-Check Details}
\label{app:sampler}

\paragraph{Samplers and time grid.}
The ancestral sampler is the stochastic sampler of each family with the posterior variance, and the full-length deterministic sampler is DDIM, both with all $T$ steps.
DDIM, DPM-Solver++ and UniPC visit the same 20 levels, uniform in the square root of the continuous time between $1$ and $1/T$, as in the public DPM-Solver and UniPC code.
For $T = 1000$ the levels are 999, 900, 806, 717, 633, 554, 481, 413, 350, 292, 239, 192, 150, 113, 81, 54, 33, 17, 6 and 0.
The grids for $T = 500$ and $T = 250$, and for 12 and 8 NFE, follow the same rule.

\paragraph{UniPC.}
We use the data-prediction form with a second-order multistep predictor and the corrector that needs no extra network evaluation.
The solver takes a first-order step into the last level and returns the clean prediction there.
We clamp the clean prediction to the data range at every step, as in the public samplers.

\paragraph{Calibration.}
One map acts before the network evaluation at every level except the first, which is pure noise, and one acts after the corrector step at every level except the first and the last (\cref{alg:fmc}).
After the second map, we recompute the noise estimate from the calibrated state and the clean prediction.
The pilot batch has 16{,}384 noise sequences drawn with a fixed seed.
At 20 NFE on the benchmark, the clip of \cref{eq:gain} is never active, and all fitted gains lie between 0.70 and 1.34.
We fit the final map of \methodplus{} on the returned pilot samples, which needs no further network evaluation, and clamp its output to the data range.

\paragraph{Self-check.}
In the self-check (\cref{sec:protocol}), each of the 200 bootstrap replicates resamples the \cfid{} encoder features of the validation data and of both generated batches with the same rows for both solvers.
Each budget of 20, 12 and 8 NFE has its own self-check.

\begin{algorithm}[tb]
  \caption{Sampling with \methodplus{} on a predictor-corrector solver using $N$ NFE. \method{} uses the identity for $C^{\mathrm{fin}}$.}
  \label{alg:fmc}
  \begin{algorithmic}
    \STATE {\bfseries Input:} grid $t_1 > \dots > t_N$, stored maps $C^{\mathrm{pre}}_i, C^{\mathrm{post}}_i, C^{\mathrm{fin}}$
    \STATE $x \sim \mathcal{N}(0, I)$
    \FOR{$i = 1$ {\bfseries to} $N$}
      \STATE {\bfseries if} $i \ge 2$: $x \leftarrow C^{\mathrm{pre}}_i(x)$
      \STATE $\xhat \leftarrow$ clean prediction of the network at $(x, t_i)$
      \STATE {\bfseries if} $i = N$: {\bfseries return} $C^{\mathrm{fin}}(\xhat)$
      \STATE {\bfseries if} $i \ge 2$: $x \leftarrow C^{\mathrm{post}}_i\big(\text{corrector step at } t_i \text{ using } \xhat\big)$
      \STATE $x \leftarrow$ predictor step from $t_i$ to $t_{i+1}$
    \ENDFOR
  \end{algorithmic}
\end{algorithm}

\begin{figure}[!htb]
  \centering
  \includegraphics[width=\textwidth]{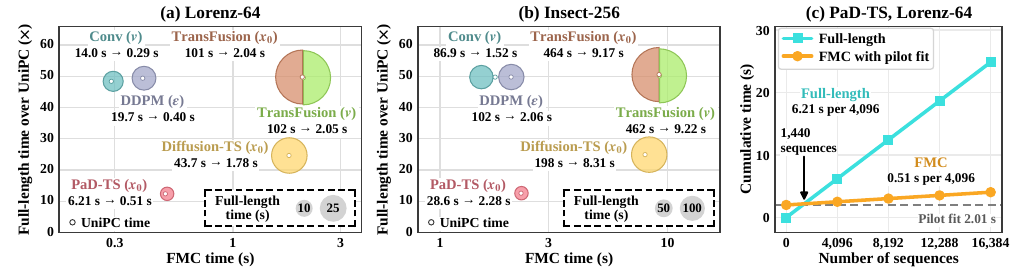}
  \caption{Wall-clock time to draw 4{,}096 sequences with one model per family and data set. (a,~b)~\method{} time (log scale) and full-length time as a multiple of UniPC time. Labels give the times of the full-length sampler and \method{} in seconds, and circle area is proportional to full-length time. (c)~Cumulative time for the model where the pilot fit pays off last. The other eleven models break even after 288 to 1{,}415 sequences. These counts exclude the self-check, which needs twice as many network evaluations as the pilot fit. \methodplus{} times match \method{} within 1\%.}
  \label{fig:timing}
\end{figure}

\paragraph{Wall-clock time.}\label{app:timing}
Calibration adds at most 4.3\% to the time of 20-NFE UniPC, for both \method{} and \methodplus{} (\cref{fig:timing}).
We time one model of each family on Lorenz-64 and on Insect-256, on one NVIDIA H200 GPU.
Each 20-NFE time is the median of three rounds for 4{,}096 sequences on the same noise, with rotated order after one warm-up run.
UniPC takes 0.29 to 9.22 seconds per 4{,}096-sequence batch, and the full-length deterministic sampler takes 12 to 51 times as long, timed over 50 steps and scaled to $T$.
The pilot fit takes 1.1 to 37.1 seconds per model, about four times one UniPC batch.
With the self-check, it needs about as many network evaluations as 1{,}000 samples from a 1000-step sampler.

\section{Training-Free Corrections}
\label{app:baselines}

We compare 148 configurations of six corrections on the 20-NFE grid of \cref{app:sampler}. All six corrections run on UniPC, and those defined on DDIM also run on DDIM.
The parameter grids were fixed in advance and centred on small strengths, which worked best in a trial on development models.

\begin{table}[!t]
  \caption{Training-free corrections on the benchmark. Ratios are geometric means of \cfid{} relative to 20-NFE UniPC over all 66 settings or the 44 settings of the four high-bias families. Lower is better. The oracle picks the best parameters of each correction per setting on test \cfid{}, with the choice made by the self-check as a further candidate. The same oracle gives 0.45 for \method{}, taking the better of UniPC and \method{}. The win counts compare \method{} and \methodplus{} with the corrections in (a), over the 39 settings where the self-check selects \method{}. $^{\dagger}$The final map of \methodplus{} was chosen on these models, and \cref{tab:main} evaluates it on held-out models.}
  \label{tab:baselines}
  \centering
  \footnotesize
  \begin{subtable}[t]{0.40\linewidth}
    \centering
    \caption{Parameters selected by the self-check}
    \label{tab:baselines:a}
    \begin{tabular}{@{}l S[table-format=1.2] S[table-format=1.2]@{}}
\toprule
Method & {All 66} & {High-bias 44} \\
\midrule
Epsilon scaling & 0.69 & 0.57 \\
Time shift & 0.80 & 0.71 \\
Manifold constraint & 0.96 & 0.94 \\
Frequency regulation & 0.83 & 0.76 \\
Spectral correction & 0.81 & 0.73 \\
Spectral alignment & 0.88 & 0.83 \\
\midrule
\method{} & \snd{}{0.46}{} & \snd{}{0.33}{} \\
\methodplus{}$^{\dagger}$ & \best 0.40 & \best 0.26 \\
\bottomrule
\end{tabular}

  \end{subtable}\hfill
  \begin{subtable}[t]{0.56\linewidth}
    \centering
    \caption{Oracle ratios and settings won against (a)}
    \label{tab:baselines:b}
    \begin{tabular}{@{}l S[table-format=1.2] S[table-format=2.0, table-column-width=\eqcol] S[table-format=2.0, table-column-width=\eqcol]@{}}
\toprule
\headspan{Correction} & {Oracle} & \multicolumn{2}{c}{Settings won by (of 39)} \\
\cmidrule(l){3-4}
 & {All 66} & {\method{}} & {\methodplus{}} \\
\midrule
Epsilon scaling & 0.68 & 35 & 38 \\
Time shift & 0.79 & 39 & 39 \\
Manifold constraint & 0.96 & 38 & 38 \\
Frequency regulation & 0.83 & 39 & 39 \\
Spectral correction & 0.80 & 36 & 37 \\
Spectral alignment & 0.88 & 39 & 39 \\
\bottomrule
\end{tabular}

  \end{subtable}
\end{table}

\paragraph{Configurations.}
Epsilon scaling \citep{ning2024elucidating} divides the predicted noise by a factor at every step.
We use ten constant factors from 0.97 to 1.03 and one linear schedule, each with and without scaling at the first step, on UniPC and DDIM (44 configurations).
Time shift \citep{li2024timeshift} searches a window of noise levels for the one whose marginal variance matches that of the current state.
We use three windows and three cut-off levels, with two variance targets on UniPC and one on DDIM (27 configurations).
The manifold constraint \citep{yao2025manifold} rescales the clean prediction of each sample to the average variance of a full-length reference chain at the same level.
The correction stops at a threshold level, and we use two thresholds on UniPC and DDIM (4 configurations).

Frequency regulation \citep{yu2025frequency} applies a one-level Haar wavelet transform after each update and reweights the low and high bands.
We use six low-band and five high-band weights, without the pair that changes nothing (29 configurations).
Spectral correction guidance \citep{kim2026spectral} moves the band powers of each sample part of the way to a target after each update.
We replace its power-law target with the exact target of \cref{eq:target} and use five strengths, two band layouts and two ranges of levels (20 configurations).
Spectral alignment, as \citet{kobayashi2026spectral} call their method, corrects the state along the gradient of a log-spectral loss.
We replace its fitted reference curve with the average spectrum of the clean prediction under forward inputs.
We use six step sizes, two asymmetry coefficients and two forms of the gradient (24 configurations).

\paragraph{Per-model selection.}
We screen all configurations on 4{,}096 samples, evaluate the three best on 16{,}384 samples with the bootstrap, and keep the top one if it passes the two conditions of \cref{sec:check}.
On stage~2, where we specified the comparison before running any correction, the self-check selects \method{} for 91\% of the models and each correction for 20\% to 77\%.
In the high-bias families, the selected frequency-regulation weights often lie at the edge of the grid, so a wider grid may strengthen this correction.

\paragraph{Single global configuration.}
Without selection per model, the corrections bring almost no gain.
With the best single configuration for all 33 settings of stage~1, picked in hindsight on test data, five methods stay within 2\% of UniPC, and the manifold constraint has about four times its \cfid{}.
On stage~2, the same procedure leaves five methods within 3\% of UniPC and the manifold constraint at nearly twice its \cfid{}.

\section{Where the Calibration Acts}
\label{app:where}

\subsection{Calibration in the Loop and at the Output}

\begin{figure}[!htb]
  \centering
  \includegraphics[width=\textwidth]{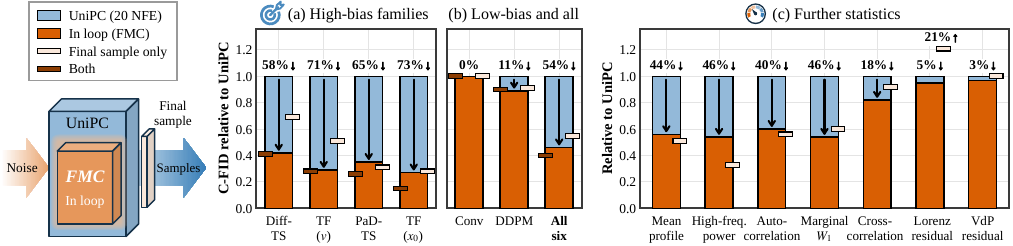}
  \caption{Where calibration acts on the benchmark, relative to 20-NFE UniPC. Percentages give the change of \method{} from UniPC, and plates mark the other two placements. (a,~b)~\cfid{}, geometric mean over the 11 data sets per family. The self-check applies \method{} in 9, 8, 9, 11, 0, and 2 settings, left to right. (c)~Geometric means over 66 settings, 48 for cross-correlation, and 12 each for Lorenz and Van der Pol (VdP) residuals. The final map alone raises the Lorenz residual by 21\%. Diff-TS is Diffusion-TS and TF is TransFusion.}
  \label{fig:where}
\end{figure}

When the error arises along the path, calibrating the states inside the sampling loop, as \method{} does, works better than calibrating only the final sample.
We ran the final map of \cref{sec:final} alone and together with \method{} on all benchmark models, each variant with its own pilot fit and self-check.
\method{} has a lower \cfid{} than the final map alone in all 17 settings of Diffusion-TS and TransFusion ($v$) where the self-check applies it (\cref{fig:where}).

\phantomsection\label{tab:whereother}
The two placements improve different statistics (\cref{fig:where}c).
The final map sets the moments of the output and gives the lower mean-profile shift, high-frequency power error and autocorrelation error.
\method{} lets the network continue from a corrected state at every step and gives the lower cross-correlation error and Lorenz residual.
With the self-check, neither placement raises \cfid{} by more than 5\% in any setting, whereas without it \method{} does so in two settings and the final map in six.

Applying \method{} and the final map together, which we call both maps, gives the lowest average \cfid{} in \cref{fig:where}.
In four settings, however, the \cfid{} of both maps exceeds that of \method{} by more than 5\%. We therefore defined \methodplus{} on these models to let the self-check choose between \method{} and both maps.
\methodplus{} improves on \method{} in about half of the settings and stays within 0.6\% of it in the others.

\subsection{\methodplus{} on Held-Out Models}
\label{app:ten}

\begin{figure}[!htb]
  \centering
  \includegraphics[width=\textwidth]{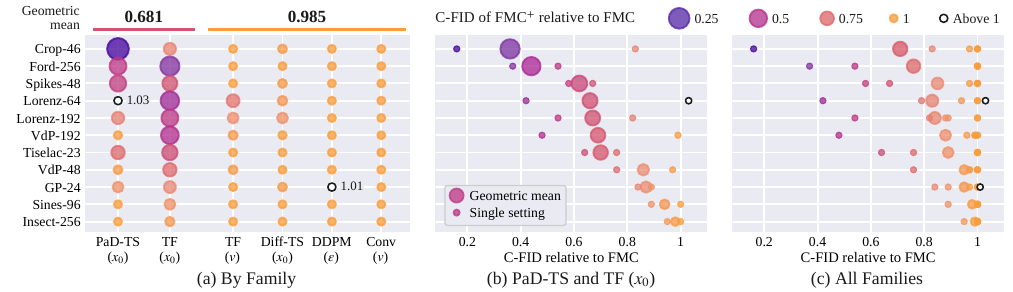}
  \caption{\cfid{} of \methodplus{} relative to \method{} on the held-out models. Larger and darker dots mark lower ratios, and open circles mark ratios of 1.005 or more. (a)~All 66 settings, with geometric means over PaD-TS and TransFusion ($x_0$) and over the other four families. (b,~c)~Geometric means per data set over PaD-TS and TransFusion ($x_0$) and over all six families, with single settings as small dots.}
  \label{fig:tends}
\end{figure}

\methodplus{} has the lowest average \cfid{} on the held-out models and meets all its criteria (\cref{tab:criteria}).
The gain over \method{} comes from PaD-TS and TransFusion ($x_0$), where \methodplus{} lowers \cfid{} by a further 32\%, compared with 1.5\% in the other four families (\cref{fig:tends}).
The benchmark shows the same pattern, with 37\% and 1.2\%.

The choices of the self-check hold up on test data.
The self-check adds the final map for two thirds of the 110 models and keeps the base solver for 18\%.
Among the models with the final map, 86\% have a lower test \cfid{} than with \method{}, and none is more than 8\% higher.

We trained the 110 models from unused seeds with the data sets, recipes and code of \cref{app:data}, three per setting for PaD-TS and TransFusion ($x_0$) and one for the other four families.
The value of a setting is the mean \cfid{} over its models and three sampling seeds, using the sampler that the self-check chose for each model.

\paragraph{Moment and distributional statistics.}
\methodplus{} lowers the mean-profile shift, high-frequency power error, autocorrelation error and marginal distance of UniPC by 55\%, 78\%, 54\% and 53\%. With \method{}, the reductions are 45\%, 53\%, 43\% and 44\%.
The cross-correlation error falls by 14\% with \methodplus{} and by 13\% with \method{}.

\begin{figure}[!htb]
  \centering
  \includegraphics[width=\textwidth]{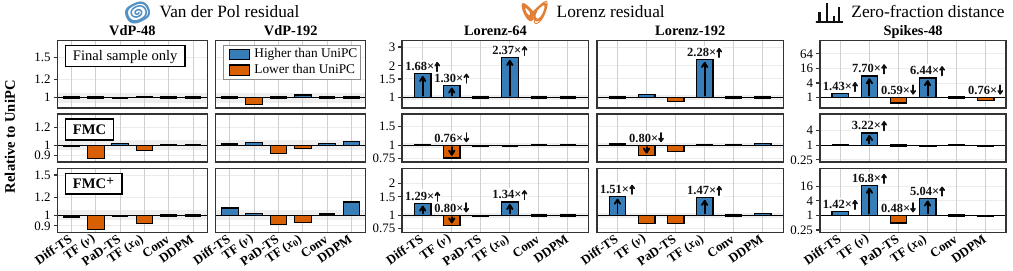}
  \caption{Structural statistics on held-out models relative to UniPC (log scale, lower is better). Multiples are printed from a factor of 1.25, and grey bands span $\pm$5\%. VdP and Lorenz report equation residuals, and Spikes-48 reports the distance of the zero fraction from that of the training data. All three variants use the self-check.}
  \label{fig:tenstruct}
\end{figure}

\paragraph{Structural statistics.}
On average, \method{} preserves the structure of the synthetic data better than \methodplus{}, whose error is 16\% higher over all 30 settings with a structural statistic (\cref{fig:tenstruct}).
On the 12 Lorenz settings, \method{} lowers the residual by 5\% relative to UniPC, whereas \methodplus{} raises it by 7\% and the final map alone by 23\%.
On Spikes-48, the zero-fraction distance of \method{} is at most 2\% above that of UniPC in five families, and it rises from 0.0385 to 0.1239 for TransFusion ($v$).
\methodplus{} halves this distance for PaD-TS, from 0.632 to 0.312, but raises it to more than five times that of \method{} for both TransFusion variants.
In the other eight settings where \methodplus{} exceeds \method{} by more than 5\%, the increase is at most 49\%.

\section{Evaluation on Published Benchmarks}
\label{app:bench}

\subsection{Diffusion-TS}
\label{app:six}

On Sines and MuJoCo, the two Diffusion-TS data sets with independent sequences, \method{} has a lower \cfid{} than the full-length deterministic sampler in all nine runs of each and meets all three criteria fixed in advance (\cref{tab:six}).
We evaluate Diffusion-TS on the six data sets of its original evaluation, with three models and nine runs per data set.
With \method{}, the residual between positions and velocities on MuJoCo is 0.095, the same as for the full-length deterministic sampler.
The full-length samplers use 500 steps on Sines, Stocks and ETTh and 1000 steps on MuJoCo, Energy and fMRI.

On the other four data sets, real training data have about the same \cfid{} as the samples, so the comparison rests on Sines and MuJoCo.
ETTh, Stocks and Energy are sliding windows of one long series, with test windows from a later period than training.
The fMRI set holds windows of simulated recordings from 50 subjects, split by subject with test windows from eight unseen subjects.
The self-check keeps the calibration for all three models on Sines, MuJoCo, ETTh and fMRI and the base solver on Stocks and Energy.

\begin{table}[!t]
  \centering
  \begin{minipage}[t]{0.56\linewidth}
    \centering
    \caption{\cfid{} of Diffusion-TS on the six data sets of its original evaluation (mean of nine runs, lower is better). The last eight samplers use 20 NFE. Best in bold, second best underlined.}
    \label{tab:six}
    \footnotesize\setlength{\tabcolsep}{4pt}
    \begin{tabular}{@{}l cc cccc@{}}
\toprule
 & \multicolumn{2}{c}{Independent} & \multicolumn{4}{c}{Windows of recordings} \\
\cmidrule(lr){2-3}\cmidrule(l){4-7}
Sampler & Sines & MuJoCo & ETTh & fMRI & Stocks & Energy \\
\midrule
Real data & 0.0084 & 0.0599 & 2.84 & 0.604 & 84.7 & 16.8 \\
\midrule
Ancestral & 0.0157 & \textbf{0.0609} & 3.24 & 0.573 & 85.9 & 17.5 \\
Deterministic & 0.0201 & 0.0784 & 3.21 & 0.596 & 86.7 & 16.8 \\
\midrule
UniPC & 0.0198 & 0.0802 & 3.19 & 0.589 & 86.5 & 16.3 \\
\method{} & \textbf{0.0089} & \underline{0.0614} & 2.83 & 0.522 & 86.5 & 16.3 \\
Epsilon scaling & 0.0163 & 0.0696 & 2.43 & \underline{0.520} & \textbf{81.7} & 15.6 \\
Time shift & \underline{0.0106} & 0.0802 & \textbf{1.98} & 0.592 & 86.5 & \textbf{14.6} \\
Manifold constraint & 0.0198 & 0.0802 & 3.19 & 0.589 & 84.0 & \underline{15.3} \\
Frequency regulation & 0.0124 & 0.0669 & 3.19 & \textbf{0.519} & 86.5 & 16.3 \\
Spectral correction & 0.0184 & 0.0802 & 3.19 & \textbf{0.519} & 86.5 & 16.3 \\
Spectral alignment & 0.0196 & 0.0802 & \underline{2.10} & 0.542 & \underline{81.8} & 15.4 \\
\bottomrule
\end{tabular}

  \end{minipage}\hfill
  \begin{minipage}[t]{0.41\linewidth}
    \centering
    \caption{Our models against the numbers printed in the two papers, both with the public samplers (lower is better, n.r.\ is not reported).}
    \label{tab:homerepro}
    \footnotesize\setlength{\tabcolsep}{4pt}
    \begin{tabular}{@{}l cc cc@{}}
\toprule
 & \multicolumn{2}{c}{VDS} & \multicolumn{2}{c}{FDDS} \\
\cmidrule(lr){2-3}\cmidrule(l){4-5}
PaD-TS & Printed & Ours & Printed & Ours \\
\midrule
Sines & 0.0005 & 0.0004 & 0.0003 & 0.0002 \\
MuJoCo & n.r. & 0.0040 & n.r. & 0.0113 \\
Stocks & 0.0029 & 0.0641 & 0.0588 & 0.2785 \\
Energy & 0.0019 & 0.0086 & 0.0442 & 0.0930 \\
\midrule
 & \multicolumn{2}{c}{Discriminative} & \multicolumn{2}{c}{Predictive} \\
\cmidrule(lr){2-3}\cmidrule(l){4-5}
TransFusion & Printed & Ours & Printed & Ours \\
\midrule
Sines & 0.097 & 0.094 & 0.243 & 0.251 \\
Stocks & 0.498 & 0.440 & 0.060 & 0.062 \\
Energy & 0.332 & 0.461 & 0.011 & 0.012 \\
Air quality & 0.148 & 0.213 & 0.001 & 0.003 \\
\bottomrule
\end{tabular}

  \end{minipage}
\end{table}

\subsection{PaD-TS and TransFusion}
\label{app:home}

\paragraph{Independent and overlapping sequences.}
Stocks, Energy and Air quality are overlapping windows of one long series.
PaD-TS trains on all windows and scores its samples against the training data, so for its two data sets of this kind we split the same windows at random into a validation and a test half.
TransFusion holds out a random 20\% of the windows, which overlap the training windows in time, and we use them as the test part.
Its validation part is a random subset of the training windows.
In these five settings, the test data are close to the training data.
The protocol therefore counts gains and the comparison with the public samplers on the three settings with independent sequences, and it reports the other five in full.

\paragraph{Samplers and metrics.}
The public sampler is the sampling function of each repository with all $T$ steps, called unchanged with the network in evaluation mode.
Each setting has nine runs, and a run draws as many samples as the test part holds, up to 4{,}096.
We compute the metrics of the two papers with the original files of the public code.

\paragraph{Results on paper metrics.}
\methodplus{} also improves the main metric of each paper over UniPC in every setting (\cref{tab:paper}, with \cfid{} in \cref{tab:home}).
It has the lowest VDS in all four PaD-TS settings.
FDDS compares the cross-correlations between channels, whereas our maps treat each channel separately, and the best sampler on FDDS varies across the four data sets.
On TransFusion, \methodplus{} lowers the long-sequence discriminative score of \method{} on all three data sets where the self-check applies the final map, most strongly on Stocks.
\method{} also has a lower \cfid{} than the public sampler with dropout active, as in the training script of TransFusion, in all four settings.

\begin{table}[!t]
  \caption{Results on the benchmarks of the PaD-TS and TransFusion papers, with three models per setting. Indep.\ marks independent test sequences, and Selected counts models where the self-check selects \method{}. \cfid{} is in absolute units, with Real as the real-data level. For PaD-TS, the metric of the original paper is VDS, which compares samples with training sequences, and for TransFusion it is the long-sequence discriminative score. Lower is better for all metrics. \methodplus{} is scored in the separate evaluation of \cref{app:two}. Best in bold, second best underlined.}
  \label{tab:home}
  \centering
  \footnotesize
  \setlength{\tabcolsep}{3.4pt}
  \begin{tabular}{@{}ll c c c c ccc cccc@{}}
\toprule
\headspan{Data set} & \headspan{Model} & \headspan{Indep.} & \headspan{Selected} & \headspan{Real} & \multicolumn{4}{c}{\cfid{}} & \multicolumn{4}{c}{Metric of the original paper} \\
\cmidrule(lr){6-9}\cmidrule(l){10-13}
 & & & & & Public (NFE) & UniPC & \method & \methodplus & Public & UniPC & \method & \methodplus \\
\midrule
Sines & PaD-TS & \yes & 1 & 0.0066 & 0.0139 (250) & 0.0109 & \underline{0.0103} & \textbf{0.0102} & \underline{0.0005} & \underline{0.0005} & \textbf{0.0004} & \textbf{0.0004} \\
MuJoCo & PaD-TS & \yes & 2 & 0.0506 & 0.1110 (500) & 0.0728 & \underline{0.0639} & \textbf{0.0628} & 0.0054 & 0.0027 & \underline{0.0020} & \textbf{0.0019} \\
Stocks & PaD-TS & \no & 2 & 0.0022 & 0.5107 (250) & 0.1399 & \underline{0.0330} & \textbf{0.0249} & 0.0602 & 0.0151 & \underline{0.0030} & \textbf{0.0018} \\
Energy & PaD-TS & \no & 3 & 0.0110 & 0.1210 (500) & 0.0502 & \underline{0.0367} & \textbf{0.0325} & 0.0092 & 0.0035 & \underline{0.0021} & \textbf{0.0020} \\
\midrule
Sines & TransFusion & \yes & 3 & 0.0339 & 0.1546 (1000) & \underline{0.0965} & \textbf{0.0556} & \textbf{0.0556} & 0.122 & \underline{0.108} & \textbf{0.025} & \textbf{0.025} \\
Stocks & TransFusion & \no & 3 & 0.0071 & 0.0685 (1000) & 0.0701 & \underline{0.0198} & \textbf{0.0194} & 0.460 & 0.493 & \underline{0.377} & \textbf{0.037} \\
Energy & TransFusion & \no & 3 & 0.0017 & \underline{0.0163} (1000) & 0.0225 & \textbf{0.0057} & \textbf{0.0057} & 0.465 & 0.477 & \underline{0.331} & \textbf{0.205} \\
Air quality & TransFusion & \no & 2 & 0.0241 & 0.0865 (1000) & 0.0645 & \textbf{0.0540} & \underline{0.0541} & 0.231 & 0.263 & \underline{0.186} & \textbf{0.129} \\
\bottomrule
\end{tabular}

\end{table}

\paragraph{Reproduction of published scores.}
\cref{tab:homerepro} compares our models with the printed numbers, using the public sampler and the sample counts of the public scripts.
The protocol counts a score as matched when it lies within a factor of two of the printed value.
TransFusion matches on all four data sets in the discriminative score and on three in the predictive score.
PaD-TS matches on Sines, and on Stocks and Energy our models reach the level of the unchanged public script, although the printed VDS is lower (\cref{app:models}).
All samplers in a setting run on the same models, so the comparison between samplers does not depend on this match.

\subsection{\methodplus{} on PaD-TS and TransFusion}
\label{app:two}

\begin{figure}[!htb]
  \centering
  \includegraphics[width=\textwidth]{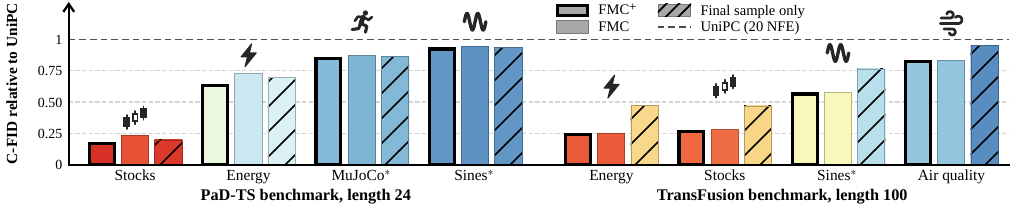}
  \caption{\cfid{} on the published benchmarks relative to 20-NFE UniPC (nine runs per setting). All three variants use the self-check. Asterisks mark data sets with independent test sequences.}
  \label{fig:two}
\end{figure}

\methodplus{} lowers the \cfid{} of UniPC in all eight settings, by 6\% to 82\% (\cref{fig:two}), and meets all its criteria (\cref{tab:criteria}).
The average reduction is 51\% for \methodplus{}, 49\% for \method{} and 39\% for the final map alone.
\methodplus{} matches or improves on the final map alone in all eight settings and in all but two of the 72 runs.
The study reuses the 24 models of \cref{app:home} with their seeds and initial noise and reproduces their \cfid{} for UniPC and \method{}.

\begin{table}[!t]
  \caption{Both metrics of each original paper for every sampler (mean of nine runs, lower is better). As publ.\ is the public sampler of TransFusion with dropout active, as in its training script. Public and As publ.\ come from the evaluation of \cref{app:home}, and the other columns come from that of \cref{app:two}, with the self-check. The scoring networks of TransFusion are trained anew in each evaluation, so the same sampler differs between the two by up to 5.0\%. Best in bold, second best underlined.}
  \label{tab:paper}\label{tab:twopaper}\label{tab:homepad}\label{tab:hometf}
  \centering
  \footnotesize
  \setlength{\tabcolsep}{4pt}
\begin{tabular}{@{}l S[table-format=1.4] S[table-format=1.4] S[table-format=1.4] S[table-format=1.4] S[table-format=1.4] S[table-format=1.4] S[table-format=1.4] S[table-format=1.4] S[table-format=1.4] S[table-format=1.4]@{}}
\toprule
\headspanb{PaD-TS} & \multicolumn{5}{c}{VDS} & \multicolumn{5}{c}{FDDS} \\
\cmidrule(lr){2-6}\cmidrule(l){7-11}
 & {Public} & {UniPC} & {\method{}} & \hd{Final}{only} & {\methodplus{}} & {Public} & {UniPC} & {\method{}} & \hd{Final}{only} & {\methodplus{}} \\
\midrule
Sines & \snd{}{0.0005}{} & \snd{}{0.0005}{} & \best 0.0004 & \best 0.0004 & \best 0.0004 & \best 0.0003 & \best 0.0003 & \snd{}{0.0004}{} & \snd{}{0.0004}{} & 0.0007 \\
MuJoCo & 0.0054 & 0.0027 & \snd{}{0.0020}{} & \best 0.0019 & \best 0.0019 & 0.0165 & \best 0.0139 & \snd{}{0.0141}{} & 0.0155 & 0.0157 \\
Stocks & 0.0602 & 0.0151 & 0.0030 & \snd{}{0.0023}{} & \best 0.0018 & 0.2777 & 0.2514 & 0.2642 & \best 0.2436 & \snd{}{0.2512}{} \\
Energy & 0.0092 & 0.0035 & \snd{}{0.0021}{} & 0.0022 & \best 0.0020 & 0.0952 & 0.0706 & \snd{}{0.0560}{} & 0.0633 & \best 0.0540 \\
\bottomrule
\end{tabular}
\par\vspace{5pt}
\begin{tabular}{@{}l S[table-format=1.4] S[table-format=1.3] S[table-format=1.4] S[table-format=1.4] S[table-format=1.4] S[table-format=1.4] S[table-format=1.4] S[table-format=1.4] S[table-format=1.4] S[table-format=1.4] S[table-format=1.4] S[table-format=1.4]@{}}
\toprule
\headspanb{TransFusion} & \multicolumn{6}{c}{Long-sequence discriminative score} & \multicolumn{6}{c}{Long-sequence predictive score} \\
\cmidrule(lr){2-7}\cmidrule(l){8-13}
 & {Public} & \hd{As}{publ.} & {UniPC} & {\method{}} & \hd{Final}{only} & {\methodplus{}} & {Public} & \hd{As}{publ.} & {UniPC} & {\method{}} & \hd{Final}{only} & {\methodplus{}} \\
\midrule
Sines & 0.122 & \snd{}{0.091}{} & 0.108 & \best 0.025 & 0.265 & \best 0.025 & 0.2491 & 0.2484 & \snd{}{0.2483}{} & \best 0.2479 & \best 0.2479 & \best 0.2479 \\
Stocks & 0.460 & 0.486 & 0.478 & \snd{}{0.384}{0} & 0.390 & \best 0.037 & \snd{}{0.0620}{} & 0.0628 & \snd{}{0.0620}{} & \best 0.0619 & \snd{}{0.0620}{} & \best 0.0619 \\
Energy & 0.465 & 0.324 & 0.474 & 0.333 & \best 0.026 & \snd{}{0.205}{0} & \snd{}{0.0117}{} & \best 0.0116 & 0.0118 & \best 0.0116 & \best 0.0116 & \best 0.0116 \\
Air quality & 0.231 & \best 0.100 & 0.274 & 0.195 & 0.187 & \snd{}{0.129}{0} & 0.0025 & \best 0.0016 & 0.0028 & 0.0025 & 0.0024 & \snd{}{0.0022}{} \\
\bottomrule
\end{tabular}

\end{table}

\section{Further Metrics, NFE Budgets, Diagnostics and Ablations}
\label{app:full}

\begin{figure}[!htb]
  \centering
  \includegraphics[width=\textwidth]{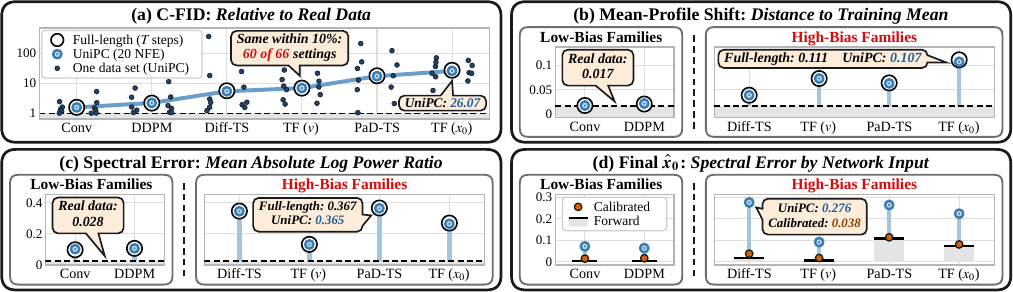}
  \caption{The bias and where it arises, averaged over 11 data sets with three models and three sampling seeds each. Dashed lines mark held-out real data. (a)~\cfid{} relative to the real-data level (geometric means, log scale). (b)~Mean-profile shift and (c)~spectral error (arithmetic means). (d)~Spectral error of the clean prediction $\hat{x}_0$ at the last noise level, in four frequency bands, for inputs from forward-noised training data (Forward), the UniPC path and the calibrated path.}
  \label{fig:biasfull}
\end{figure}

In all six families, 20-NFE UniPC has nearly the same bias as the full-length sampler (\cref{fig:biasfull}).

\paragraph{Self-check outcomes on test data.}
\phantomsection\label{tab:selfcheck}
Of the 133 models that the self-check calibrates, all but one have a lower \cfid{} than UniPC on test data, and the remaining one is 6\% higher.
For the 65 models that keep the base solver, calibration would have lowered test \cfid{} by more than 5\% for 28 and raised it by more than 5\% for nine, by up to a factor of 2.2.
Without the self-check, the average \cfid{} is nearly the same, but two settings rise to 1.5 and 2.1 times UniPC.

Across all 66 settings, the state-power deviation at the last level has a rank correlation of $-0.65$ with the \cfid{} ratio of calibrating every model relative to UniPC.

\paragraph{Structural statistics on the benchmark.}
\phantomsection\label{tab:structure}
\method{} lowers the Lorenz and Van der Pol residuals of UniPC by up to 24\% and never raises them by more than 4\%.
For every sampler, the fraction of exact zeros in the sparse channel stays below the training level of 0.787, and \method{} changes it by at most 0.05.

\paragraph{Uncertainty of the main ratios.}
All 95\% intervals of the main ratios lie below one.
We resample the 66 settings with replacement 10{,}000 times with a fixed seed and take percentiles of the geometric mean.
On the held-out models, the intervals relative to UniPC are $[0.32, 0.52]$ for \methodplus{} and $[0.38, 0.58]$ for \method{}.
For \methodplus{}, they are $[0.80, 0.93]$ relative to \method{} and $[0.63, 0.80]$ relative to the final map alone.
On the benchmark, the intervals for \method{} are $[0.38, 0.56]$ relative to UniPC and $[0.60, 0.76]$ relative to epsilon scaling, paired per setting.

\begin{figure}[!htb]
  \centering
  \includegraphics[width=\textwidth]{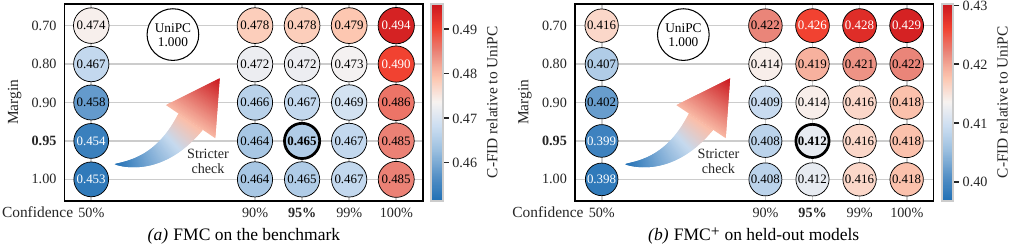}
  \caption{Self-check with other thresholds, applied afterwards, for (a)~\method{} on the benchmark and (b)~\methodplus{} on held-out models. Bubbles show geometric means of \cfid{} relative to 20-NFE UniPC over 66 settings. The heavy outline marks the thresholds used in the paper.}
  \label{fig:threshold}
\end{figure}

\paragraph{Self-check thresholds.}
The results barely depend on the thresholds of the self-check.
We fixed the margin (0.95) and the confidence level (95\%) in advance and then re-applied the self-check to the stored values with other choices (\cref{fig:threshold}).
Across all tested thresholds, \method{} lowers \cfid{} relative to UniPC by 51\% to 55\% on the benchmark and \methodplus{} by 57\% to 60\% on the held-out models. No setting exceeds UniPC by more than 3.8\%.

\begin{figure}[!htb]
  \centering
  \includegraphics[width=\textwidth]{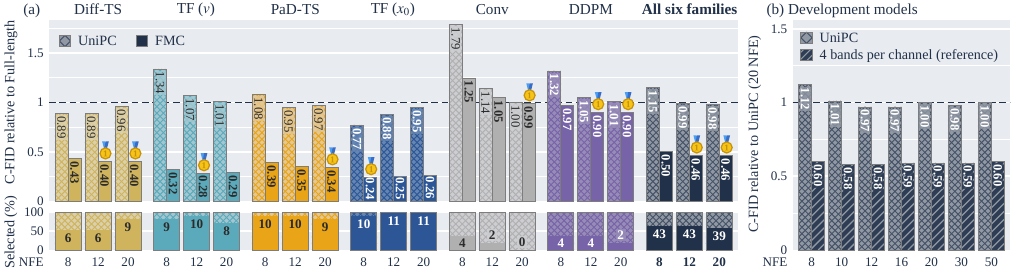}
  \caption{NFE budgets. (a)~\cfid{} on the benchmark relative to the full-length deterministic sampler (geometric means, dashed line at 1). Medals mark the lowest value of each family, with ties at two decimals. The lower row shows the share and count of settings where the self-check selects \method{} for all three models. (b)~\cfid{} on the 42 development models relative to 20-NFE UniPC. Striped bars show the ablation reference (\cref{app:ablation}), which calibrates every model.}
  \label{fig:budget}
\end{figure}

\paragraph{NFE budgets from 8 to 50.}
On average, more steps do not help beyond about 10 to 12 NFE, whereas calibration helps at every budget (\cref{fig:budget}).
On the 42 development models of \cref{app:ablation}, the \cfid{} of UniPC is 12\% higher at 8 NFE than at 20 NFE and stays within 3\% of the 20-NFE level from 10 NFE on.

\subsection{Ablations}
\label{app:ablation}

The ablation uses 42 development models, namely Diffusion-TS and the DDPM Transformer on GP-24, Sines-96, VdP-48, Lorenz-64, Spikes-48, Tiselac-23 and Crop-46, with three models and six runs per setting. Every variant calibrates all models without the self-check.
The reference configuration uses four frequency bands per channel, matches mean and power, fits maps on a pilot batch of 16{,}384 sequences, and applies them before each network evaluation and after each corrector step (\cref{tab:ablationfull}).
The full-length run fits its maps on 4{,}096 sequences.
Fitting the reference band gains per channel lowers the \cfid{} of UniPC by 41\%, compared with 34\% when all channels share them.
Fitting the maps on the generated batch itself lowers \cfid{} by 46\% but makes the samples depend on each other, so \method{} uses frozen maps.

\begin{table}[!t]
  \caption{All ablations on the 42 development models (\cfid{} relative to 20-NFE UniPC, geometric mean over 14 settings, lower is better). Each variant changes one element of the reference configuration (ref.). Without calibration, the five base solvers give 1.77, 0.95, 1.01, 1.12 and 1.00. The last rows count settings more than 5\% above UniPC and settings below the full-length deterministic sampler.}
  \label{tab:ablationfull}
  \centering
  \footnotesize
  \renewcommand{\arraystretch}{0.92}
  \begin{tabular*}{\textwidth}{@{\extracolsep{\fill}}l cccccccccc@{}}
\toprule
 & \multicolumn{5}{c}{Granularity} & \multicolumn{2}{c}{Matched moments} & \multicolumn{3}{c}{Placement} \\
\cmidrule(lr){2-6}\cmidrule(lr){7-8}\cmidrule(lr){9-11}
 & 1 band & 2 bands & \hd{4 bands}{(ref.)} & 8 bands & \hd{Per freq.}{(\method{})} & \hd{Mean}{only} & \hd{Power}{only} & \hd{Final}{sample} & \hd{Before}{network} & \hd{After}{corrector} \\
\midrule
\cfid{} & 0.72 & 0.60 & 0.59 & 0.59 & 0.57 & 0.77 & 0.74 & 0.71 & 0.58 & 0.61 \\
Above 1.05 & 0 & 2 & 1 & 1 & 0 & 0 & 1 & 1 & 1 & 2 \\
Below full-length & 12 & 12 & 12 & 12 & 14 & 10 & 13 & 11 & 13 & 12 \\
\bottomrule
\end{tabular*}
\par\vspace{8pt}
\begin{tabular*}{\textwidth}{@{\extracolsep{\fill}}l cccccccc@{}}
\toprule
 & \multicolumn{3}{c}{Pilot size} & \multicolumn{5}{c}{Base solver} \\
\cmidrule(lr){2-4}\cmidrule(lr){5-9}
 & $n = 1{,}024$ & $n = 4{,}096$ & $n = 65{,}536$ & \hd{DDIM}{20 NFE} & \hd{DPM-Solver++}{20 NFE} & \hd{Full-length}{$T$ steps} & \hd{UniPC}{8 NFE} & \hd{UniPC}{50 NFE} \\
\midrule
\cfid{} & 0.77 & 0.63 & 0.58 & 0.61 & 0.58 & 0.63 & 0.60 & 0.60 \\
Above 1.05 & 7 & 2 & 1 & 2 & 1 & 2 & 2 & 2 \\
Below full-length & 8 & 11 & 13 & 10 & 13 & 11 & 11 & 12 \\
\bottomrule
\end{tabular*}

\end{table}

\FloatBarrier
\section{Full Per-Setting Results}
\label{app:cells}

\begin{figure}[p]
  \centering
  \includegraphics[width=\textwidth]{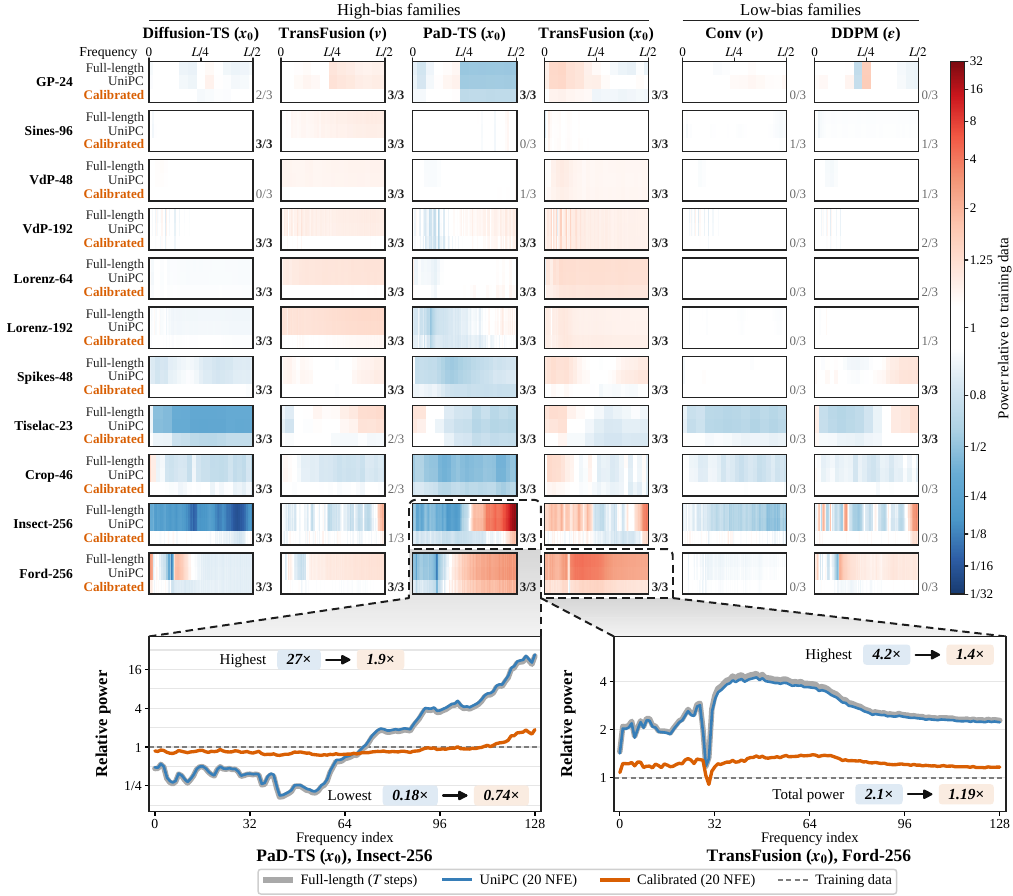}
  \caption{Power of the generated samples relative to the training data at each frequency for all 66 settings. Calibrated is \method{} in every setting, including those where the self-check keeps UniPC, and the label $k/3$ counts the models for which the self-check selects it. The lower panels enlarge the settings with the highest ratio at a single frequency and the highest total power under UniPC. $L$ is the sequence length.}
  \label{fig:spectra}
\end{figure}

\cref{tab:mainall} gives the family averages of all samplers, \cref{tab:tencells} every held-out setting, and \cref{fig:spectra} the power spectra of every benchmark setting.
\phantomsection\label{tab:cells198}\label{tab:cells1}\label{tab:cells2}\label{tab:basecells}\label{tab:basecells2}

\begin{table}[!t]
  \caption{\cfid{} of all samplers by family (geometric mean over eleven data sets, lower is better), relative to real data on the benchmark and to 20-NFE UniPC on held-out models. Best in bold, second best underlined per row within each model set. $^{\ast}T=500$ on Tiselac-23.}
  \label{tab:mainall}
  \centering
  \definecolor{cFDEBDD}{HTML}{FDEBDD}%
\fontsize{8.5}{10.2}\selectfont\setlength{\tabcolsep}{2.116pt}\renewcommand{\arraystretch}{0}\setlength{\extrarowheight}{0pt}%
\setlength{\aboverulesep}{0pt}\setlength{\belowrulesep}{0pt}\setlength{\cmidrulekern}{2.5pt}%
\begin{tabular}{@{}l@{\hspace{8pt}}l@{\hspace{8pt}}r@{\hspace{9pt}}cc cccc cc@{\hspace{14.0pt}}c@{}ccc}
\noalign{\vskip 0.800pt}
\rule[-2.79pt]{0pt}{12.20pt}\raisebox{-5.80pt}[0pt][0pt]{Bias} & \raisebox{-5.80pt}[0pt][0pt]{Family} & \raisebox{-5.80pt}[0pt][0pt]{$T$} & \multicolumn{2}{c}{Full length} & \multicolumn{4}{c}{20 NFE} & \multicolumn{2}{c@{\hspace{14.0pt}}}{8 NFE} &  & \multicolumn{3}{c}{Held-out models, 20 NFE} \\
\noalign{\vskip-13.000pt}
\specialrule{0.8pt}{0pt}{0pt}
\noalign{\vskip 12.200pt}
\noalign{\vskip 0.400pt}
\rule[-3.79pt]{0pt}{12.20pt} &  &  & Ancestral & DDIM & DDIM & DPM-Solver++ & UniPC & \cellcolor{cFDEBDD}+\,FMC & UniPC & \cellcolor{cFDEBDD}+\,FMC &  & +\,final map & \cellcolor{cFDEBDD}+\,FMC & \cellcolor{cFDEBDD}+\,FMC\textsuperscript{+} \\
\noalign{\vskip-12.600pt}
\arrayrulecolor{black}\cmidrule[0.4pt](lr){4-5}\cmidrule[0.4pt](lr){6-9}\cmidrule[0.4pt](lr{\dimexpr16.5pt-\tabcolsep\relax}){10-11}\cmidrule[0.4pt](l){13-15}\arrayrulecolor{black}
\noalign{\vskip 12.200pt}
\noalign{\vskip 0.500pt}
\rule[-2.79pt]{0pt}{12.20pt}\raisebox{-16.80pt}[0pt][0pt]{High} & Diffusion-TS & 500 & \makebox[19.12pt][r]{5.35} & \makebox[19.12pt][r]{5.71} & \makebox[19.12pt][r]{6.93} & \makebox[19.12pt][r]{5.18} & \makebox[19.12pt][r]{5.48} & \cellcolor{cFDEBDD}\makebox[14.88pt][r]{\textbf{2.28}} & \makebox[19.12pt][r]{5.10} & \cellcolor{cFDEBDD}\makebox[14.88pt][r]{\underline{2.44}} &  & \makebox[14.88pt][r]{0.69} & \cellcolor{cFDEBDD}\makebox[14.88pt][r]{\underline{0.41}} & \cellcolor{cFDEBDD}\makebox[14.88pt][r]{\textbf{0.40}} \\
\noalign{\vskip-12.700pt}
\specialrule{0.5pt}{0pt}{0pt}
\noalign{\vskip 12.200pt}
\rule[-2.79pt]{0pt}{11.20pt} & TransFusion ($v$) & 1000 & \makebox[19.12pt][r]{9.62} & \makebox[19.12pt][r]{6.97} & \makebox[19.12pt][r]{10.12} & \makebox[19.12pt][r]{7.54} & \makebox[19.12pt][r]{7.02} & \cellcolor{cFDEBDD}\makebox[14.88pt][r]{\textbf{2.03}} & \makebox[19.12pt][r]{9.30} & \cellcolor{cFDEBDD}\makebox[14.88pt][r]{\underline{2.26}} &  & \makebox[14.88pt][r]{0.50} & \cellcolor{cFDEBDD}\makebox[14.88pt][r]{\underline{0.27}} & \cellcolor{cFDEBDD}\makebox[14.88pt][r]{\textbf{0.26}} \\
\rule[-2.79pt]{0pt}{11.20pt} & PaD-TS & 250\rlap{$^{\ast}$} & \makebox[19.12pt][r]{26.19} & \makebox[19.12pt][r]{17.95} & \makebox[19.12pt][r]{23.41} & \makebox[19.12pt][r]{18.53} & \makebox[19.12pt][r]{17.38} & \cellcolor{cFDEBDD}\makebox[14.88pt][r]{\textbf{6.04}} & \makebox[19.12pt][r]{19.31} & \cellcolor{cFDEBDD}\makebox[14.88pt][r]{\underline{6.96}} &  & \makebox[14.88pt][r]{\underline{0.35}} & \cellcolor{cFDEBDD}\makebox[14.88pt][r]{0.38} & \cellcolor{cFDEBDD}\makebox[14.88pt][r]{\textbf{0.28}} \\
\rule[-3.79pt]{0pt}{12.20pt} & TransFusion ($x_0$) & 1000 & \makebox[19.12pt][r]{49.95} & \makebox[19.12pt][r]{27.39} & \makebox[19.12pt][r]{18.03} & \makebox[19.12pt][r]{24.70} & \makebox[19.12pt][r]{26.07} & \cellcolor{cFDEBDD}\makebox[14.88pt][r]{\underline{7.03}} & \makebox[19.12pt][r]{21.19} & \cellcolor{cFDEBDD}\makebox[14.88pt][r]{\textbf{6.65}} &  & \makebox[14.88pt][r]{0.30} & \cellcolor{cFDEBDD}\makebox[14.88pt][r]{\underline{0.29}} & \cellcolor{cFDEBDD}\makebox[14.88pt][r]{\textbf{0.19}} \\
\noalign{\vskip 0.350pt}
\rule[-2.79pt]{0pt}{12.20pt}\raisebox{-5.60pt}[0pt][0pt]{Low} & Conv & 1000 & \makebox[19.12pt][r]{1.78} & \makebox[19.12pt][r]{\underline{1.61}} & \makebox[19.12pt][r]{4.17} & \makebox[19.12pt][r]{2.00} & \makebox[19.12pt][r]{\textbf{1.60}} & \cellcolor{cFDEBDD}\makebox[14.88pt][r]{\textbf{1.60}} & \makebox[19.12pt][r]{2.89} & \cellcolor{cFDEBDD}\makebox[14.88pt][r]{2.01} &  & \makebox[14.88pt][r]{1.00} & \cellcolor{cFDEBDD}\makebox[14.88pt][r]{1.00} & \cellcolor{cFDEBDD}\makebox[14.88pt][r]{1.00} \\
\noalign{\vskip-12.550pt}
\arrayrulecolor{black!45}\cmidrule[0.35pt]{1-15}\arrayrulecolor{black}
\noalign{\vskip 12.200pt}
\rule[-3.79pt]{0pt}{12.20pt} & DDPM & 1000 & \makebox[19.12pt][r]{\underline{2.07}} & \makebox[19.12pt][r]{2.22} & \makebox[19.12pt][r]{4.50} & \makebox[19.12pt][r]{2.26} & \makebox[19.12pt][r]{2.25} & \cellcolor{cFDEBDD}\makebox[14.88pt][r]{\textbf{2.00}} & \makebox[19.12pt][r]{2.93} & \cellcolor{cFDEBDD}\makebox[14.88pt][r]{2.14} &  & \makebox[14.88pt][r]{\underline{0.98}} & \cellcolor{cFDEBDD}\makebox[14.88pt][r]{\textbf{0.94}} & \cellcolor{cFDEBDD}\makebox[14.88pt][r]{\textbf{0.94}} \\
\noalign{\vskip 0.500pt}
\multicolumn{3}{@{}l}{All families} & \rule[-3.79pt]{0pt}{13.20pt}\makebox[19.12pt][r]{7.93} & \makebox[19.12pt][r]{6.42} & \makebox[19.12pt][r]{9.07} & \makebox[19.12pt][r]{6.57} & \makebox[19.12pt][r]{6.31} & \cellcolor{cFDEBDD}\makebox[14.88pt][r]{\textbf{2.93}} & \makebox[19.12pt][r]{7.40} & \cellcolor{cFDEBDD}\makebox[14.88pt][r]{\underline{3.21}} &  & \makebox[14.88pt][r]{0.57} & \cellcolor{cFDEBDD}\makebox[14.88pt][r]{\underline{0.47}} & \cellcolor{cFDEBDD}\makebox[14.88pt][r]{\textbf{0.41}} \\
\noalign{\vskip-13.700pt}
\specialrule{0.5pt}{0pt}{0pt}
\noalign{\vskip 13.200pt}
\specialrule{0.8pt}{0pt}{0pt}
\end{tabular}%

\end{table}

\begin{table}[!t]
  \caption{\cfid{} in every setting of the held-out models (lower is better), as the mean of nine runs for PaD-TS and TransFusion ($x_0$) and of three runs for the other families. In each family, the first four rows apply one sampler to all models, and the next three use the self-check. Kept counts models where \methodplus{} keeps a calibration. Best in bold, second best underlined in each row group.}
  \label{tab:tencells}\label{tab:tencells1}\label{tab:tencells2}
  \centering
  \footnotesize
  \setlength{\tabcolsep}{4pt}\renewcommand{\arraystretch}{0.92}
  \begin{tabular}{@{}lll S[table-format=1.4] S[table-format=1.4] S[table-format=1.4] S[table-format=1.4] S[table-format=1.4] S[table-format=1.4] S[table-format=1.4] S[table-format=1.4] S[table-format=1.4] S[table-format=1.4] S[table-format=1.4]@{}}
\toprule
\multicolumn{2}{@{}l}{Family} & Sampler & \hd{GP-}{24} & \hd{Sines-}{96} & \hd{VdP-}{48} & \hd{VdP-}{192} & \hd{Lorenz-}{64} & \hd{Lorenz-}{192} & \hd{Spikes-}{48} & \hd{Tiselac-}{23} & \hd{Crop-}{46} & \hd{Insect-}{256} & \hd{Ford-}{256} \\
\midrule
\familyspan{Diffusion-TS} & \groupspan{All models} & UniPC & 0.0148 & 0.0848 & 0.0130 & \snd{}{0.0073}{} & 0.0092 & 0.0278 & 0.0657 & 0.1194 & 0.0596 & 5.064 & 0.1258 \\
 &  & In loop & \snd{}{0.0132}{} & \snd{}{0.0355}{} & \snd{}{0.0125}{} & \best 0.0064 & \snd{}{0.0061}{} & \snd{}{0.0187}{} & \snd{}{0.0117}{} & \best 0.0286 & \snd{}{0.0139}{} & \best 0.2371 & \best 0.1009 \\
 &  & Final only & \best 0.0128 & 0.0661 & 0.0131 & 0.0080 & 0.0073 & 0.0233 & 0.0205 & 0.0639 & 0.0176 & 3.999 & \snd{}{0.1034}{} \\
 &  & Both & \best 0.0128 & \best 0.0354 & \best 0.0122 & \best 0.0064 & \best 0.0057 & \best 0.0167 & \best 0.0113 & \snd{}{0.0307}{} & \best 0.0135 & \snd{}{0.2377}{} & \best 0.1009 \\
\addlinespace[2pt]
 & \groupspan{Self-check} & \method{} & \snd{}{0.0132}{} & \snd{}{0.0355}{} & \best 0.0125 & \best 0.0064 & \snd{}{0.0061}{} & \snd{}{0.0187}{} & \snd{}{0.0117}{} & \best 0.0286 & \snd{}{0.0139}{} & \best 0.2371 & \best 0.1009 \\
 &  & Final only & \best 0.0128 & 0.0661 & \snd{}{0.0130}{} & \snd{}{0.0073}{} & 0.0073 & 0.0278 & 0.0205 & \snd{}{0.0639}{} & 0.0176 & \snd{}{3.999}{0} & \snd{}{0.1034}{} \\
 &  & \methodplus{} & \best 0.0128 & \best 0.0354 & \best 0.0125 & \best 0.0064 & \best 0.0057 & \best 0.0167 & \best 0.0113 & \best 0.0286 & \best 0.0135 & \best 0.2371 & \best 0.1009 \\
 &  & Kept & {1 of 1} & {1 of 1} & {1 of 1} & {1 of 1} & {1 of 1} & {1 of 1} & {1 of 1} & {1 of 1} & {1 of 1} & {1 of 1} & {1 of 1} \\
\midrule
\familyspan{TransFusion ($v$)} & \groupspan{All models} & UniPC & 0.0471 & 0.0906 & 0.0617 & 0.0893 & 0.1992 & 0.2588 & 0.0246 & 0.1785 & 0.0612 & 0.0265 & 0.0863 \\
 &  & In loop & \best 0.0123 & \best 0.0423 & \snd{}{0.0265}{} & \snd{}{0.0338}{} & \snd{}{0.0155}{} & \snd{}{0.0333}{} & \best 0.0111 & \best 0.0201 & \best 0.0036 & \best 0.0219 & \best 0.0670 \\
 &  & Final only & \snd{}{0.0124}{} & 0.0579 & 0.0608 & 0.0849 & 0.0477 & 0.0599 & 0.0146 & 0.0483 & 0.0224 & 0.0232 & 0.0783 \\
 &  & Both & \best 0.0123 & \snd{}{0.0427}{} & \best 0.0258 & \best 0.0324 & \best 0.0123 & \best 0.0295 & \snd{}{0.0112}{} & \snd{}{0.0204}{} & \snd{}{0.0037}{} & \snd{}{0.0221}{} & \snd{}{0.0671}{} \\
\addlinespace[2pt]
 & \groupspan{Self-check} & \method{} & \best 0.0123 & \best 0.0423 & \snd{}{0.0265}{} & \snd{}{0.0338}{} & \snd{}{0.0155}{} & \snd{}{0.0333}{} & \best 0.0111 & \best 0.0201 & \best 0.0036 & \best 0.0265 & \best 0.0670 \\
 &  & Final only & \snd{}{0.0124}{} & \snd{}{0.0579}{} & 0.0617 & 0.0849 & 0.0477 & 0.0599 & 0.0146 & \snd{}{0.0483}{} & \snd{}{0.0224}{} & \best 0.0265 & 0.0783 \\
 &  & \methodplus{} & \best 0.0123 & \best 0.0423 & \best 0.0258 & \best 0.0324 & \best 0.0123 & \best 0.0295 & \snd{}{0.0112}{} & \best 0.0201 & \best 0.0036 & \best 0.0265 & \snd{}{0.0671}{} \\
 &  & Kept & {1 of 1} & {1 of 1} & {1 of 1} & {1 of 1} & {1 of 1} & {1 of 1} & {1 of 1} & {1 of 1} & {1 of 1} & {0 of 1} & {1 of 1} \\
\midrule
\familyspan{PaD-TS} & \groupspan{All models} & UniPC & 0.0558 & 0.0314 & 0.0157 & 0.3090 & 0.0697 & 1.531 & 0.1516 & 0.0822 & 0.7208 & 0.3941 & 1.329 \\
 &  & In loop & 0.0249 & \best 0.0301 & \snd{}{0.0143}{} & \snd{}{0.2479}{} & \best 0.0380 & \snd{}{0.8886}{} & 0.0260 & 0.0212 & 0.1016 & \snd{}{0.1340}{} & 0.1531 \\
 &  & Final only & \best 0.0222 & 0.0309 & 0.0155 & 0.3148 & 0.0630 & 1.271 & \snd{}{0.0229}{} & \snd{}{0.0181}{} & \snd{}{0.0225}{} & \best 0.1303 & \snd{}{0.1096}{} \\
 &  & Both & \snd{}{0.0224}{} & \snd{}{0.0302}{} & \best 0.0138 & \best 0.2465 & \snd{}{0.0390}{} & \best 0.7280 & \best 0.0150 & \best 0.0161 & \best 0.0161 & 0.1950 & \best 0.0825 \\
\addlinespace[2pt]
 & \groupspan{Self-check} & \method{} & 0.0249 & \best 0.0314 & \snd{}{0.0143}{} & \snd{}{0.2479}{} & \best 0.0380 & \snd{}{0.8886}{} & 0.0260 & 0.0212 & 0.1016 & \snd{}{0.1340}{} & 0.1531 \\
 &  & Final only & \best 0.0222 & \best 0.0314 & 0.0153 & 0.3090 & 0.0652 & 1.271 & \snd{}{0.0229}{} & \snd{}{0.0181}{} & \snd{}{0.0225}{} & \best 0.1303 & \snd{}{0.1096}{} \\
 &  & \methodplus{} & \snd{}{0.0223}{} & \best 0.0314 & \best 0.0138 & \best 0.2463 & \snd{}{0.0390}{} & \best 0.7280 & \best 0.0150 & \best 0.0161 & \best 0.0161 & \snd{}{0.1340}{} & \best 0.0825 \\
 &  & Kept & {3 of 3} & {0 of 3} & {3 of 3} & {3 of 3} & {3 of 3} & {3 of 3} & {3 of 3} & {3 of 3} & {3 of 3} & {3 of 3} & {3 of 3} \\
\midrule
\familyspan{TransFusion ($x_0$)} & \groupspan{All models} & UniPC & 0.1185 & 0.1513 & 0.0906 & 0.1498 & 0.2349 & 0.1150 & 0.2051 & 0.3860 & 0.1692 & 0.9475 & 1.605 \\
 &  & In loop & 0.0403 & \snd{}{0.0856}{} & \snd{}{0.0668}{} & 0.1352 & 0.0975 & \snd{}{0.0748}{} & 0.0447 & 0.0544 & \snd{}{0.0295}{} & \snd{}{0.0631}{} & 0.1611 \\
 &  & Final only & \snd{}{0.0353}{} & 0.0948 & 0.0827 & \snd{}{0.0960}{} & \snd{}{0.0968}{} & 0.0751 & \snd{}{0.0377}{} & \snd{}{0.0448}{} & 0.0355 & 0.1791 & \snd{}{0.1280}{} \\
 &  & Both & \best 0.0348 & \best 0.0763 & \best 0.0509 & \best 0.0668 & \best 0.0414 & \best 0.0407 & \best 0.0298 & \best 0.0345 & \best 0.0245 & \best 0.0613 & \best 0.0591 \\
\addlinespace[2pt]
 & \groupspan{Self-check} & \method{} & 0.0403 & \snd{}{0.0856}{} & \snd{}{0.0668}{} & 0.1386 & 0.0975 & \snd{}{0.0748}{} & 0.0447 & 0.0544 & \snd{}{0.0295}{} & \snd{}{0.0631}{} & 0.1611 \\
 &  & Final only & \snd{}{0.0353}{} & 0.0948 & 0.0823 & \snd{}{0.0960}{} & \snd{}{0.0968}{} & 0.0751 & \snd{}{0.0377}{} & \snd{}{0.0448}{} & 0.0355 & 0.1791 & \snd{}{0.1280}{} \\
 &  & \methodplus{} & \best 0.0339 & \best 0.0763 & \best 0.0509 & \best 0.0668 & \best 0.0414 & \best 0.0407 & \best 0.0300 & \best 0.0345 & \best 0.0245 & \best 0.0602 & \best 0.0591 \\
 &  & Kept & {3 of 3} & {3 of 3} & {3 of 3} & {3 of 3} & {3 of 3} & {3 of 3} & {3 of 3} & {3 of 3} & {3 of 3} & {3 of 3} & {3 of 3} \\
\midrule
\familyspan{Conv ($v$)} & \groupspan{All models} & UniPC & \best 0.0118 & 0.0332 & \best 0.0113 & \snd{}{0.0080}{} & 0.0066 & 0.0149 & \best 0.0089 & 0.0308 & 0.0061 & \snd{}{0.0369}{} & \best 0.0507 \\
 &  & In loop & \best 0.0118 & \best 0.0323 & \snd{}{0.0115}{} & \best 0.0079 & \snd{}{0.0059}{} & \best 0.0137 & \best 0.0089 & \best 0.0263 & \snd{}{0.0052}{} & 0.0622 & 0.0521 \\
 &  & Final only & \best 0.0118 & 0.0325 & 0.0120 & 0.0081 & \best 0.0058 & 0.0139 & \snd{}{0.0091}{} & 0.0277 & \best 0.0051 & \best 0.0304 & \snd{}{0.0519}{} \\
 &  & Both & \best 0.0118 & \snd{}{0.0324}{} & \snd{}{0.0115}{} & \best 0.0079 & \best 0.0058 & \snd{}{0.0138}{} & \best 0.0089 & \snd{}{0.0268}{} & \snd{}{0.0052}{} & 0.0628 & 0.0522 \\
\addlinespace[2pt]
 & \groupspan{Self-check} & \method{} & \best 0.0118 & \best 0.0332 & \best 0.0113 & \best 0.0079 & \best 0.0066 & \best 0.0149 & \best 0.0089 & \best 0.0308 & \best 0.0061 & \best 0.0369 & \best 0.0507 \\
 &  & Final only & \best 0.0118 & \best 0.0332 & \best 0.0113 & \snd{}{0.0080}{} & \best 0.0066 & \best 0.0149 & \best 0.0089 & \best 0.0308 & \best 0.0061 & \best 0.0369 & \best 0.0507 \\
 &  & \methodplus{} & \best 0.0118 & \best 0.0332 & \best 0.0113 & \best 0.0079 & \best 0.0066 & \best 0.0149 & \best 0.0089 & \best 0.0308 & \best 0.0061 & \best 0.0369 & \best 0.0507 \\
 &  & Kept & {0 of 1} & {0 of 1} & {0 of 1} & {1 of 1} & {0 of 1} & {0 of 1} & {0 of 1} & {0 of 1} & {0 of 1} & {0 of 1} & {0 of 1} \\
\midrule
\familyspan{DDPM ($\epsilon$)} & \groupspan{All models} & UniPC & \best 0.0120 & 0.0387 & \best 0.0110 & \snd{}{0.0073}{} & 0.0082 & 0.0254 & 0.0109 & 0.0334 & 0.0116 & \best 0.1406 & \best 0.1618 \\
 &  & In loop & 0.0122 & \best 0.0328 & \snd{}{0.0114}{} & \best 0.0069 & \best 0.0068 & \best 0.0173 & \best 0.0099 & \best 0.0194 & \best 0.0048 & 0.2303 & \snd{}{0.1647}{} \\
 &  & Final only & \snd{}{0.0121}{} & \snd{}{0.0345}{} & 0.0123 & 0.0074 & 0.0089 & 0.0322 & 0.0103 & 0.0205 & \snd{}{0.0059}{} & \snd{}{0.1897}{} & 0.1655 \\
 &  & Both & \snd{}{0.0121}{} & \best 0.0328 & \snd{}{0.0114}{} & \best 0.0069 & \snd{}{0.0070}{} & \snd{}{0.0201}{} & \snd{}{0.0100}{} & \snd{}{0.0195}{} & \best 0.0048 & 0.2312 & 0.1651 \\
\addlinespace[2pt]
 & \groupspan{Self-check} & \method{} & \best 0.0120 & \best 0.0328 & \best 0.0110 & \best 0.0069 & \best 0.0082 & \best 0.0173 & \best 0.0099 & \best 0.0334 & \best 0.0116 & \best 0.1406 & \best 0.1618 \\
 &  & Final only & \snd{}{0.0121}{} & \snd{}{0.0345}{} & \best 0.0110 & \snd{}{0.0073}{} & \best 0.0082 & \snd{}{0.0254}{} & 0.0103 & \best 0.0334 & \best 0.0116 & \best 0.1406 & \best 0.1618 \\
 &  & \methodplus{} & \snd{}{0.0121}{} & \best 0.0328 & \best 0.0110 & \best 0.0069 & \best 0.0082 & \best 0.0173 & \snd{}{0.0100}{} & \best 0.0334 & \best 0.0116 & \best 0.1406 & \best 0.1618 \\
 &  & Kept & {1 of 1} & {1 of 1} & {0 of 1} & {1 of 1} & {0 of 1} & {1 of 1} & {1 of 1} & {0 of 1} & {0 of 1} & {0 of 1} & {0 of 1} \\
\bottomrule
\end{tabular}

\end{table}

\FloatBarrier

\FloatBarrier

\end{document}